\pdfoutput=1
\documentclass[10pt,twocolumn,letterpaper]{article}

\usepackage[pagenumbers]{cvpr}

\usepackage{microtype}

\makeatletter
\newcommand{\myparagraph}{\@startsection{paragraph}{4}{\z@}%
  {0.3em plus 0.1em minus 0.1em}{-1em}{\normalfont\normalsize\bfseries}}
\makeatother

\definecolor{cvprblue}{rgb}{0.21,0.49,0.74}
\usepackage[pagebackref,breaklinks,colorlinks,allcolors=cvprblue]{hyperref}

\usepackage{array}
\usepackage{algorithm}
\usepackage{multicol}
\usepackage[noend]{algpseudocode}
\algrenewcommand\algorithmicindent{1em}
\makeatletter
\newcommand{\LState}[1]{\State\parbox[t]{\dimexpr\linewidth-\ALG@thistlm}{\raggedright #1\strut}}
\makeatother
\usepackage{listings}
\def\confName{CVPR}
\def\confYear{2027}

\title{ARGO: Agentic Reconstruction of Physics-Grounded \\Growing Orchards from Videos}

\author{
Ruiming Du$^{1}$ \quad Yiyuan Lin$^{1}$ \quad Rundong Luo$^{1}$ \quad Yuekun Dai$^{2}$\\
Kaiwen Sheng$^{3}$ \quad Tian Qiu$^{1}$ \quad Daoyuan Jin$^{1}$ \quad Yu Jiang$^{1}$\\[2mm]
$^{1}$Cornell University \quad $^{2}$Nanyang Technological University \quad $^{3}$Stanford University\\[1mm]
{\normalsize\url{https://perrydoremi.github.io/ARGO/}}
}

\renewcommand{\abstract}{\noindent\it\ignorespaces}

\begin{document}
\twocolumn[{%
\renewcommand\twocolumn[1][]{#1}%
\maketitle
\vspace{-8mm}
\begin{center}
  \centering
  \captionsetup{type=figure}
  \includegraphics[width=\linewidth]{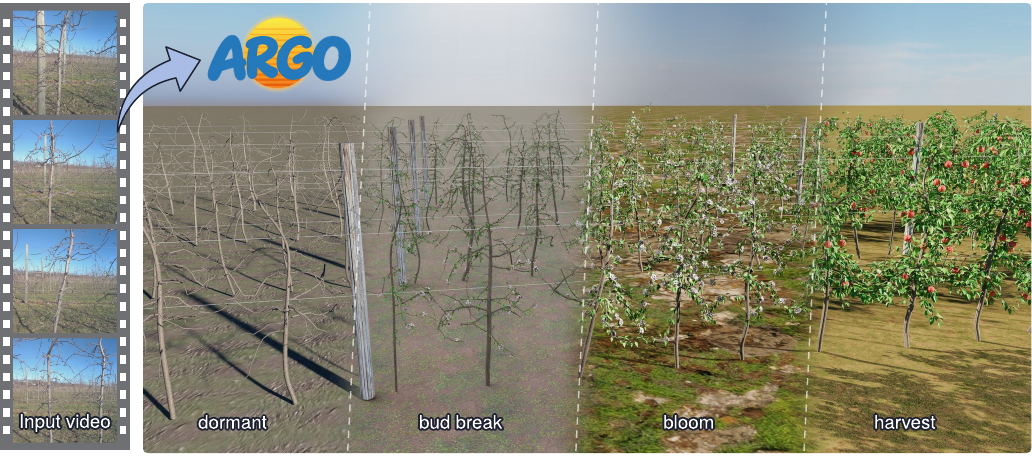}
  \vspace{-7mm}
  \captionof{figure}{\textbf{We introduce ARGO: \underline{A}gentic \underline{R}econstruction of Physics-Grounded \underline{G}rowing \underline{O}rchards.} ARGO builds the dormant orchard from the video and grows it into any stage (dormant, bud break, bloom, and harvest) with our physics- and biology-grounded procedural tree model.}
  \vspace{2mm}
  \label{fig:teaser}
\end{center}%
\noindent\makebox[\columnwidth]{\large\bf Abstract}\par
\vspace{12pt}
}]
\begin{abstract}
Autonomous orchard robotics is bottlenecked by crop seasonality and complex branch geometry and topology that evolve as plants grow. Real-to-sim digital twins promise a repeatable year-round testbed, yet existing pipelines primarily target structured indoor environments and struggle to recover intricate orchard geometry. To serve as a viable substitute for field trials, an orchard digital twin must jointly capture thin, self-occluding branch geometry, biomaterial physics under contact and load, and phenological growth across the season. However, no existing approach reconstructs observed trees from field data to drive both physical interaction and seasonal evolution. We present \textbf{ARGO} (\textbf{\underline{A}}gentic \textbf{\underline{R}}econstruction of Physics-Grounded \textbf{\underline{G}}rowing \textbf{\underline{O}}rchards), an agentic real-to-sim framework that reconstructs an orchard row from field video into a simulation-ready scene. ARGO couples vision-language agents with \textbf{L-TreeSim}, a procedural model that represents each observed tree as a parametric axial tree encoding organ topology, geometry, and lifespans. Three agents parse the row layout and initialize each axial tree for refinement, assemble the background, and tune the materials and lighting. From each reconstructed axial tree, L-TreeSim compiles both the visual mesh and a sag-free articulated physics asset governed by Euler-Bernoulli beam theory, while evolving the same structure from dormancy to harvest. On the benchmark orchard video, ARGO substantially outperforms state-of-the-art real-to-sim baselines in layout localization and 3D geometry recovery.
\end{abstract}

\section{Introduction}
\label{sec:intro}
Seasonality remains a persistent challenge for agricultural field robotics because crop phenology restricts critical field trials to narrow time windows, constraining the iterative research and development cycles needed to build robust systems. The challenge is especially pronounced in perennial cropping systems such as apple orchards, where operations like winter pruning are conducted during the dormant season and require field trials under freezing temperatures, potential snow cover, and limited daylight. Missing a critical window for data collection or evaluation often delays progress by an entire year. Autonomous orchard systems therefore evolve far more slowly than their counterparts in industrial and logistics domains, where environments can be reconstructed, controlled, and tested on demand.

Simulation offers a practical way to decouple robotics development from these seasonal constraints, providing an interactive environment in which sensing, motion, physical interaction, and failure modes are repeatable year-round. Recent advances in real-to-sim digital twins take this further, reconstructing simulation-ready scenes directly from casual video or a single image~\cite{xie2025vid2sim,han2026re3sim,xia2026simrecon,luo2026scenerig}. However, these frameworks primarily target structured indoor scenes of rigid objects, leaving a wide gap in agriculture between visual appearance recovery and truly simulation-ready scene reconstruction.

For an orchard digital twin to serve as a viable substitute for field trials, it must capture three coupled dimensions: \emph{geometry} that resolves thin, self-occluding branches with connected botanical topology; \emph{physics} that reflects realistic biomaterial properties under contact and load; and \emph{growth} that models phenological evolution from bud break and bloom to fruit development and harvest~\cite{forshey1989relationship,costes2008mapplet}. Together, these properties define a simulation-ready environment that a robot can perceive and physically manipulate, and that supports testing across the growing season. Yet existing paradigms cannot fully address these requirements. Appearance-driven real-to-sim methods capture visual textures from video~\cite{xie2025vid2sim,han2026re3sim}, but produce unstructured surfaces lacking connected branch topology or physical articulation. Conversely, tree reconstruction methods recover branch structure from scanned point clouds~\cite{du2019adtree,qiu2024appleqsm} but yield static geometry, whereas biomechanical and functional-structural plant models simulate branch physics~\cite{pirk2014windy,quigley2018realtime,munn2026orchardbench} and seasonal growth~\cite{costes2008mapplet,lopez2008lpeach}, but only on synthetic or manually digitized trees. Crucially, no integrated approach reconstructs observed trees from field data and uses them to drive both physical simulation and seasonal growth, preventing a single field capture from serving as a pre-season sim-to-real testbed.

To bridge this gap, we present \textbf{ARGO}, an agentic real-to-sim framework that reconstructs an orchard row from a field video into a simulation-ready scene. Each reconstructed tree is a \emph{parametric axial tree}, an L-system hierarchy of organs encoding their topology, geometry, and lifespans, in \textbf{L-TreeSim}, our procedural model. Recovering these trees from field video is non-trivial, as thin branches and heavy self-occlusion produce incomplete 3D observations that cannot be reliably parsed without manual tuning. ARGO automates this process with three agents that orchestrate parsing and rendering tools on a point cloud reconstructed from the video: a foreground agent parses the row layout and initializes each tree as an axial tree for refinement, while background and materials-and-lighting agents reconstruct and tune the terrain, sky, and lighting. From each reconstructed axial tree, L-TreeSim compiles both the visual mesh and an articulated physics asset governed by Euler-Bernoulli beam theory, while its growth model evolves the same structure to any phenological stage from dormancy to harvest, so that geometry, physics, and phenological state remain synchronized.

We evaluate ARGO across two commercial apple orchards captured under sunny and snow-covered conditions and a simulated orchard with per-tree ground truth. On the simulated orchard, ARGO substantially outperforms existing methods in both 3D geometric fidelity and layout localization. On the real orchards, ARGO uniquely delivers the explicit, articulated, and temporally evolving scene representations required for robot simulation. In summary, our main contributions are:
\begin{itemize}
    \item We propose \textbf{L-TreeSim}, a procedural model that compiles a tree's visual mesh and articulated physics asset from a single parametric axial tree while evolving its structure across phenological stages.
    \item Based on L-TreeSim, we present \textbf{ARGO}, an agentic real-to-sim framework that reconstructs an orchard row from field video into a simulation-ready scene jointly modeling geometry, physics, and seasonal growth.
    \item ARGO outperforms the state-of-the-art baseline in geometric accuracy, reducing the per-tree Chamfer distance from 7.45\,cm to 2.42\,cm and raising the F1 at 5\,cm from 0.583 to 0.926 on the benchmark orchard.
\end{itemize}

\section{Related Work}
\label{sec:related}

\myparagraph{Real-to-sim digital twins.} Radiance fields and Gaussian splatting reconstruct scenes from videos with high visual fidelity~\cite{mildenhall2020nerf,kerbl2023gaussian,huang2024twodgs}, yet their unstructured primitives lack the explicit object boundaries, kinematic joints, and material properties required for physical simulation. Recent real-to-sim frameworks bridge this gap by pairing neural or Gaussian rendering with extracted collision meshes~\cite{xie2025vid2sim,han2026re3sim}, decomposing scenes into instance-level primitives to assemble simulator scene graphs~\cite{xia2026simrecon}, or recovering physically valid object layouts for robot policy learning and evaluation~\cite{huang2026sparcs,wang2026tabletopgen,luo2026scenerig}. However, these pipelines target indoor, tabletop, or urban scenes of rigid objects in a static state. On orchards, their reconstructed surfaces miss or merge thin branches and cannot model mechanics or temporal change. ARGO instead reconstructs orchard rows into explicit scenes that support compliant multi-link physics and seasonal growth.

\myparagraph{Agentic 3D scene construction.} Vision-language agents automate 3D scene composition through tool use and visual verification~\cite{hu2024scenecraft,gu2025blendergym}, employing generator-verifier loops and physics critics to refine object geometry, appearance, and layout stability~\cite{yin2026viga,he2026seig,kim2026sceneconductor,xia2026sage,pfaff2026scenesmith,luo2026scenerig,chen2026agenticreal2sim}. These systems typically populate scenes with retrieved library assets or text- and image-to-3D generators, whose priors do not cover thin, self-occluding orchard branches. ARGO instead couples agents with a domain-specific procedural tree model, L-TreeSim, to recover the row layout, the geometry, and topology of each tree.

\myparagraph{Tree geometry, physics, and growth modeling.} For \emph{geometry}, tree structures are commonly recovered from 3D point clouds via laser scanning~\cite{livny2010automatic,du2019adtree,liu2021treepartnet,marks2025difts,qiu2024appleqsm,qiu2024real2sim}. Procedural generators synthesize trees from species-level rules~\cite{prusinkiewicz1990algorithmic}, and inverse procedural models fit such rules to an observed tree~\cite{stava2014inverse}, but neither reproduces the individual branches of an observed tree. For \emph{physics}, biomechanical models simulate branch deformation under load~\cite{pirk2014windy,quigley2018realtime}, building on discrete elastic rods~\cite{bergou2008der,spillmann2007corde,aubry2015trees,li2025stressful} and sag-free initialization~\cite{twigg2011sagfree,hsu2022sagfree,aubry2015trees}. For \emph{growth}, functional-structural plant models simulate seasonal development from bud fates~\cite{costes2008mapplet,renton2006similarities} to fruit growth and carbon allocation~\cite{lakso1995expolinear,fiser2017imapple,lopez2008lpeach}, following horticultural rules~\cite{forshey1989relationship}. However, existing reconstruction methods yield static geometry, while the biomechanical and growth models run on synthetic or hand-digitized trees. ARGO reconstructs the observed branches and trunk of each tree from video as a parametric axial tree in L-TreeSim, directly compiling sag-free Euler-Bernoulli articulation and seasonal growth from the same reconstruction.

\section{Method}
\label{sec:method}
\begin{figure*}[t]
  \centering
  \includegraphics[width=\linewidth]{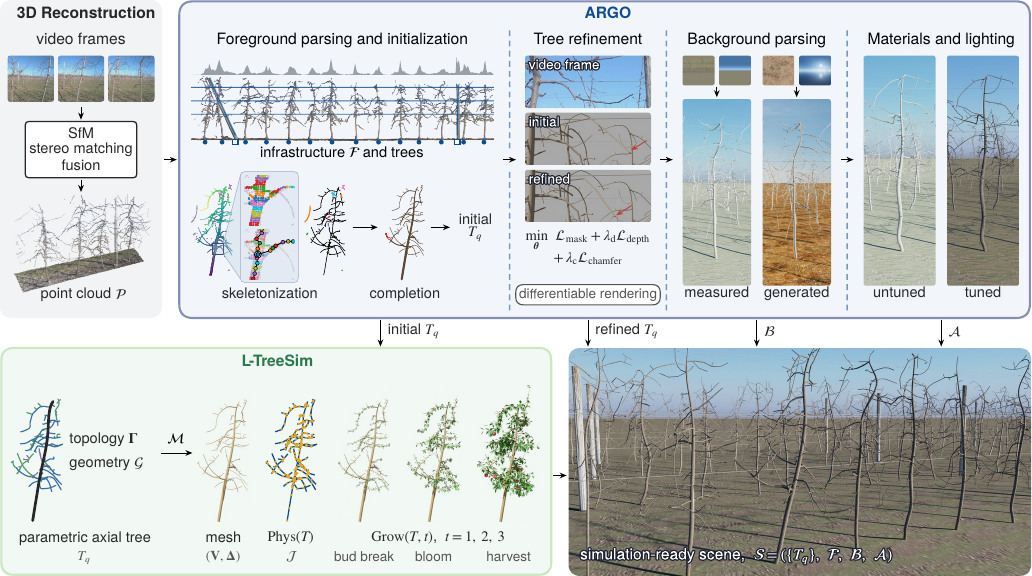}
  \caption{\textbf{ARGO turns a video of an orchard row into a simulation-ready scene whose trees can bend and grow.} It first recovers a point cloud from the frames. Agents then parse the foreground of the point cloud and build the trees, the background, and the appearance, while differentiable optimization fits every tree to the frames. Each tree is kept as one parametric axial tree in L-TreeSim, from which the same tree can then be simulated with physics and grown through the season following biological rules.}
  \label{fig:pipeline}
\end{figure*}

Given a video sequence captured along an orchard row in the field, ARGO outputs a scene $\mathcal{S}=(\{T_q\},\ \mathcal{F},\ \mathcal{B},\ \mathcal{A})$ (\cref{fig:pipeline}) that consists of parametric axial trees $T_q$, foreground infrastructure $\mathcal{F}$ (e.g., orchard trellis systems), a background $\mathcal{B}$ and appearance $\mathcal{A}$ (materials and lighting). Every tree supports two operators: $\mathrm{Phys}(T)$ turns the static tree into an articulated chain of rigid links whose joint stiffness follows Euler-Bernoulli beam theory, and $\mathrm{Grow}(T,t)$ predicts the state of the tree at a phenological time $t$.

\subsection{3D Reconstruction from Field Videos}
\label{sec:recon}

We first use SfM (COLMAP) to estimate the camera pose of every frame and the intrinsics shared by all frames. Each registered frame is then paired with a frame a few steps further along the sequence according to a target baseline-to-depth ratio (see the supplementary material), and these two frames are rectified with their SfM poses into a \emph{stereo pair}. A deep stereo matching network (FoundationStereo~\cite{wen2025foundationstereo}) then predicts the dense depth map $D_i$ for pair $i$.

Let $\mathbf{K}_i$, $\mathbf{R}_i$ and $\mathbf{C}_i$ denote the intrinsics, the world-to-camera rotation, and the center of the rectified left camera of pair $i$. A pixel $\mathbf{p}$ with homogeneous coordinates $\bar{\mathbf{p}}$ is back-projected to the 3D point
\begin{equation}
  \mathbf{X}_i(\mathbf{p}) = \mathbf{C}_i + D_i(\mathbf{p})\,\mathbf{R}_i^{\top}\mathbf{K}_i^{-1}\bar{\mathbf{p}},\qquad \mathbf{p}\in\mathcal{W}_i,
  \label{eq:backproject}
\end{equation}
where $\mathcal{W}_i$ is the set of valid pixels of the depth map (filtered by the distance).

The back-projected points from all pairs are fused on a shared grid of cubic voxels of size $\delta=1.5$\,cm. For a voxel $\mathbf{m}\in\mathbb{Z}^3$, let $\mathcal{X}_i(\mathbf{m})=\{\mathbf{X}_i(\mathbf{p}) : \mathbf{p}\in\mathcal{W}_i,\ \lfloor\mathbf{X}_i(\mathbf{p})/\delta\rfloor=\mathbf{m}\}$ be the points that depth map $i$ places in it, and let $\mathcal{V}(\mathbf{m})=\{i : \mathcal{X}_i(\mathbf{m})\neq\emptyset\}$ be the depth maps that observe it. The points in a voxel are averaged first within each depth map and then across depth maps:
\begin{align}
  \bar{\mathbf{X}}_i(\mathbf{m})&=\frac{1}{|\mathcal{X}_i(\mathbf{m})|}\sum_{\mathbf{X}\in\mathcal{X}_i(\mathbf{m})}\mathbf{X},\label{eq:centroid}\\
  \mathbf{y}(\mathbf{m})&=\frac{1}{|\mathcal{V}(\mathbf{m})|}\sum_{i\in\mathcal{V}(\mathbf{m})}\bar{\mathbf{X}}_i(\mathbf{m}).\label{eq:fuse}
\end{align}
The final fused point cloud $\mathcal{P}$ keeps one point for every voxel that at least two depth maps observe,
\begin{equation}
  \mathcal{P}=\big\{\mathbf{y}(\mathbf{m}) : |\mathcal{V}(\mathbf{m})|\ge 2\big\},
  \label{eq:cloud}
\end{equation}
which removes points only supported by a single depth map. Point colors are averaged in the same way. Finally, we fit a plane to the ground points of $\mathcal{P}$ with RANSAC and level the point cloud so that the ground is the plane $z=0$ and the $x$ axis follows the row. Together with the frames, $\mathcal{P}$ is the input to the parsing agents (\cref{sec:agents}).

\subsection{Agentic Scene Construction}
\label{sec:agents}
Three agents and one optimization stage build the scene $\mathcal{S}$ given the frames and $\mathcal{P}$. Each agent is a generator that calls tools to measure or edit the scene, paired with an independent verifier that checks the result against the frames. The foreground agent lays out the row, which gives the infrastructure $\mathcal{F}$, and for each tree, extracts an initial axial tree $T_q$ in the L-TreeSim representation. A differentiable optimization then fits each $T_q$ to the frames. The background agent measures or composes the background $\mathcal{B}$, and the materials-and-lighting agent tunes the appearance $\mathcal{A}$.

\myparagraph{Foreground parsing and initialization.}\label{sec:fg-init}

We first propose foreground candidates from histograms of the point positions in $\mathcal{P}$. Specifically, trees and posts appear as peaks in a histogram of the points along the row. Posts are also straight and gray, so we fit line segments with RANSAC to the points with low color saturation. Wires appear as peaks in a histogram of point heights along the row line. The agent inspects these candidates in the frames, labels each one as a tree, as part of the field infrastructure $\mathcal{F}$, or as neither, and adds or moves a candidate where the histogram misses a tree or misplaces it. A verifier checks the resulting layout and can return it for revision. Finally, the known post height (2.45\,m, measured in the field) sets the metric scale. 

The agent then calls the skeletonization tool on every tree. The tool decomposes the tree's point cloud into basic units. Each unit is a node of a graph and is connected to its nearby units, which gives the tree skeleton. A completion step then attaches the remaining free pieces to the tree where the junction is geometrically plausible, and assigns the radii with the pipe model (\cref{eq:thickness-concise}). The completed skeleton gives the initial axial tree $T_q$, which L-TreeSim takes to build the mesh of the tree for the initial scene (\cref{sec:ltreesim}). 

\myparagraph{Tree refinement.}\label{sec:fg-refine}
We adjust a small set of \emph{pose and shape parameters} $\boldsymbol{\theta}$ to refine the tree geometry. The trunk has a rigid placement: a yaw, a lean across and along the row, and a base offset on the ground. Every branch has a rotation by an azimuth and an elevation about its attachment point, a length scale, and a droop that bends it downward toward its tip. We search for the parameters that minimize a loss between the tree in the scene, rasterized by nvdiffrast~\cite{laine2020nvdiffrast}, and the real tree as observed in the frames, the stereo depth, and the point cloud.

\textit{Mask term.} The first term is the soft IoU~\cite{kato2018nmr,liu2019softras} loss of the tree's masks, pooled over the views,
\begin{equation}
  \mathcal{L}_{\mathrm{mask}} = 1-\frac{\sum_{v}\big\|\hat m_v\odot m_v\odot c_v\big\|_1}{\sum_{v}\big\|\big(\hat m_v+m_v-\hat m_v\odot m_v\big)\odot c_v\big\|_1},
  \label{eq:lmask}
\end{equation}
where $m_v\in[0,1]$ is the target tree mask in the frame, filtered and back-projected by its stereo depth, $\hat m_v$ is the rendering of the tree, $\odot$ is the element-wise product and $\|\cdot\|_1$ the sum over an image. Because the target tree mask may contain more noise in the canopy (the sky region), the binary weight $c_v$ excludes the mask pixels in the canopy region.

\textit{Depth term.} The second term is the mean absolute difference between the stereo depth $D_v$ and the rendered depth $\hat D_v$~\cite{zhu2022niceslam},
\begin{equation}
  \mathcal{L}_{\mathrm{depth}} = \frac{\sum_{v}\big\|\Omega_v\odot(\hat D_v-D_v)\big\|_1}{\sum_{v}\big\|\Omega_v\big\|_1},
  \label{eq:ldepth}
\end{equation}
where $\Omega_v$ marks the pixels where both depths exist.

\textit{Chamfer term.} The third term pulls the tree to the fused point cloud with a one-sided Chamfer distance~\cite{lin2023hypercd,fan2017pointset},
\begin{equation}
  \mathcal{L}_{\mathrm{chamfer}} = \frac{1}{|\mathcal{Q}|}\sum_{\mathbf{y}\in \mathcal{Q}}\operatorname{arcosh}\!\Big(1+\min_{\mathbf{x}\in C(\boldsymbol\theta)}\|\mathbf{y}-\mathbf{x}\|_2^{2}\Big),
  \label{eq:lcd}
\end{equation}
where $\mathcal{Q}\subset\mathcal{P}$ is the set of points in the tree's slice of the row and $C(\boldsymbol\theta)$ is the set of points sampled every 2\,cm along the centerlines of the tree moved by $\boldsymbol\theta$.

The final loss is a weighted sum of the three terms,
\begin{equation}
  \mathcal{L} = \mathcal{L}_{\mathrm{mask}}+\lambda_{\mathrm{d}}\,\mathcal{L}_{\mathrm{depth}}+\lambda_{\mathrm{c}}\,\mathcal{L}_{\mathrm{chamfer}}.
  \label{eq:loss}
\end{equation}
Starting from the $\boldsymbol{\theta}$ of the initial parametric axial tree, we minimize it with Adam, using $\lambda_{\mathrm{d}}=0.125$ and $\lambda_{\mathrm{c}}=4.8$ (other settings in \cref{sec:setup}). After this stage, the foreground geometry ($\mathcal{F}$ and the refined axial trees $\{T_q\}$) stays fixed.

\myparagraph{Background parsing.}\label{sec:background}
With the foreground fixed, the background $\mathcal{B}$ (the ground and the sky around the row) is built from the frames and $\mathcal{P}$. The ground mesh is fitted to the ground points from $\mathcal{P}$. The agent then inspects the frames with the foreground masked out, decides which pixels are sky and which are ground, and reads the sun direction (azimuth and elevation) from the shadows of the posts. The ground texture and the sky map are averaged from the colors of the ground and sky pixels. Separately, the agent accepts a text prompt, such as a season or a weather condition, and then composes the background from ground and sky assets retrieved from Poly Haven~\cite{polyhaven}.

\myparagraph{Materials and lighting.}\label{sec:materials}
After the foreground and background geometry is fixed, the materials-and-lighting agent tunes the scene appearance $\mathcal{A}$. The bark and ground materials are extracted from the frames with Material Palette~\cite{lopes2024materialpalette}. The agent then renders the scene, compares it with the frames, and adjusts the brightness and tint of the sky and the ground, the strength of the sun, and the color, roughness, and specular level of all foreground objects.

\subsection{L-TreeSim}
\label{sec:ltreesim}

L-TreeSim represents each reconstructed tree as a \emph{parametric axial tree} $T=(t,\mathcal{O})$, where $t$ is the phenological time and $\mathcal{O}$ is a hierarchy of organs. Its topology $\boldsymbol{\Gamma}$, geometry $\mathcal{G}$, and organ birth and death times $\mathbf{t}^{\mathrm{b}},\mathbf{t}^{\mathrm{d}}$ jointly determine the visual and physical assets:
\begin{equation}
  (\mathbf{V},\boldsymbol{\Delta},\mathcal{J})=\mathcal{M}\big(\boldsymbol{\Gamma},\mathcal{G},\mathbf{t}^{\mathrm{b}},\mathbf{t}^{\mathrm{d}};t\big),
  \label{eq:ltreesim-concise}
\end{equation}
where $\mathcal{M}$ generates mesh vertices $\mathbf{V}$, triangles $\boldsymbol{\Delta}$, and articulated links and joints $\mathcal{J}$ (\cref{sec:physics}). The growth operator evolves this same representation (\cref{sec:growth}).

\myparagraph{Topology and lifespan.}
Each organ stores its type (trunk, branch, bud, flower, or fruit), parent, attachment location, geometry, and birth and death times. The trunk is the root; a branch attaches at a normalized arc-length position $\mathrm{at}(k)\in[0,1]$ along its parent's centerline. Organ $k$ is active when $t_k^{\mathrm{b}}\le t<t_k^{\mathrm{d}}$, allowing the growth model to add and remove organs within the same hierarchy.

\myparagraph{Geometry.}
Each woody organ has geometry $\mathcal{G}_k=(\mathbf{P}_k,\mathbf{r}_k)$, including a centerline and per-point radii. We initialize the centerlines from the completed skeleton (\cref{sec:agents}) and sweep circular cross-sections along them to form the mesh. We estimate the trunk-base radius $r_{\mathrm{trunk}}$ from the point cloud and derive the remaining radii using the pipe model~\cite{shinozaki1964pipe}:
\begin{equation}
  r_k(s)=\max\!\left(r_{\mathrm{trunk}}\left(\frac{\Lambda_k(s)}{\Lambda_0(0)}\right)^{1/\gamma},\ r_{\min}\right),
  \label{eq:thickness-concise}
\end{equation}
where $\Lambda_k(s)$ counts the woody tips supported by the cross-section at arc length $s$, $\Lambda_0(0)$ is the total at the trunk base, $\gamma=2.49$ is the pipe-model exponent~\cite{costes2008mapplet}, and $r_{\min}=1.5\,\mathrm{mm}$ sets the minimum twig radius.

\subsection{Physics Model}
\label{sec:physics}
The physics operator $\mathrm{Phys}(T)$ builds the articulation $\mathcal{J}$ from the geometry of the axial tree and the material properties of the wood.

\myparagraph{Links and joints.}
Each woody organ is cut into rigid links $j$ of equal length $l_j$ and wood density $\rho=850$\,kg/m$^3$~\cite{munn2026orchardbench}. A joint sits at the base of its child link $j$ and has two degrees of freedom. The three translations and the twist about the link are locked, so the link can only bend about the two axes perpendicular to it. About each bending axis, a linear spring of stiffness $K_j$ pulls the bending angle, measured from the reconstructed pose, toward a rest angle $\varphi^{*}_j(\hat{\mathbf{a}})$ set by the sag-free initialization (given below). The joints follow the topology of the axial tree, and the base of the trunk is fixed to the ground.

\myparagraph{Stiffness.} Inspired by the vertex bending energy of discrete elastic rods~\cite{bergou2008der}, each joint carries the bending compliance of the two half-links next to it,
\begin{equation}
  \frac{1}{K_j}=\int_{0}^{l_j/2}\frac{\mathrm{d}s}{E\,I_j(s)}+\chi_j\int_{l_p/2}^{l_p}\frac{\mathrm{d}s}{E\,I_p(s)},
  \label{eq:halflink}
\end{equation}
where $E=7$\,GPa is the Young's modulus of the wood~\cite{munn2026orchardbench}, $I_j(s)=\pi r_j(s)^4/4$ is the second moment of area of the circular section in Euler-Bernoulli beam theory~\cite{gere1997mechanics} ($r_j(s)$ is the radius at distance $s$ from the base of link $j$), $p$ is the link before $j$, and $\chi_j=0$ if $j$ is the first link of a branch and $\chi_j=1$ otherwise.

\begin{table*}
  \caption{\textbf{Row layout.} All methods count the trees and posts of a row with a low MAE, and on o-sim ARGO places them most accurately.}
  \label{tab:layout}
  \centering\small
  \resizebox{\ifdim\width>\linewidth\linewidth\else\width\fi}{!}{%
\begin{tabular}{@{}l cc cc ccccc@{}}
\toprule
 & \multicolumn{2}{c}{o-sunny (3 rows, 100 trees)} & \multicolumn{2}{c}{o-snow (3 rows, 98 trees)} & \multicolumn{5}{c}{o-sim (1 row, 30 trees)} \\
\cmidrule(lr){2-3}\cmidrule(lr){4-5}\cmidrule(lr){6-10}
Method & Tree MAE $\downarrow$ & Post MAE $\downarrow$ & Tree MAE $\downarrow$ & Post MAE $\downarrow$ & Tree MAE $\downarrow$ & Post MAE $\downarrow$ & OSPA@5 $\downarrow$ & OSPA@10 $\downarrow$ & F1@10 $\uparrow$ \\
\midrule
Vid2Sim~\cite{xie2025vid2sim} & \textbf{0.67} & \textbf{0.00} & 1.33 & 0.33 & 0.00 & \textbf{0.00} & 4.91 & 8.08 & 0.559 \\
Re$^3$Sim~\cite{han2026re3sim} & 1.00 & \textbf{0.00} & 1.33 & \textbf{0.00} & 0.00 & \textbf{0.00} & 4.31 & 5.69 & 0.971 \\
SimRecon~\cite{xia2026simrecon} & 1.67 & 0.33 & \textbf{0.67} & \textbf{0.00} & 0.00 & 1.00 & 4.96 & 8.47 & 0.537 \\
ARGO (ours) & 2.00 & \textbf{0.00} & 1.33 & \textbf{0.00} & 0.00 & 1.00 & \textbf{3.63} & \textbf{4.19} & \textbf{0.985} \\
\bottomrule
\end{tabular}}
\end{table*}

\myparagraph{Sag-free initialization.}
Joints that are stress-free at the reconstructed pose would let the tree sag under its own weight. Following sag-free initialization~\cite{twigg2011sagfree,hsu2022sagfree}, each joint instead gets the rest angle that balances the weight of the wood it carries,
\begin{equation}
  \varphi^{*}_j(\hat{\mathbf{a}})=-\frac{\mathbf{M}_j\cdot\hat{\mathbf{a}}}{K_j},\qquad \mathbf{M}_j=\big(\bar{\mathbf{c}}_j-\mathbf{b}_j\big)\times\bar m_j\,\mathbf{g},
  \label{eq:gravcomp}
\end{equation}
where $\bar m_j$ and $\bar{\mathbf{c}}_j$ are the mass and the center of mass of the wood that joint $j$ carries, $\mathbf{b}_j$ is the position of the joint, $\hat{\mathbf{a}}$ is the bending axis, and $\mathbf{g}$ is the gravitational acceleration. The reconstructed pose is thus the equilibrium of the bare tree, which bends only under added loads such as fruit.

\myparagraph{Fruits and other organs.}
A fruit is a rigid sphere hung from the link of its branch by a spherical joint with a weak spring, and its stem releases when the force on it stays above the retention force of 15\,N for 0.1\,s. Buds and flowers are attached to the link of their branch at the position and direction set by the growth model (\cref{sec:growth}), and leaves grow from the buds.

\subsection{Growth Model}
\label{sec:growth}
The growth operator $\mathrm{Grow}(T,t)$ takes a parametric axial tree and returns it at any time $t$ of the season. A season has four key stages at integer times: dormant ($t=0$), bud break ($t=1$), bloom ($t=2$) and harvest ($t=3$), where at $t=4$ the tree reaches the next dormant season (\cref{fig:growth}, the first row).

\begin{figure}[t]
  \centering
  \includegraphics[width=\linewidth]{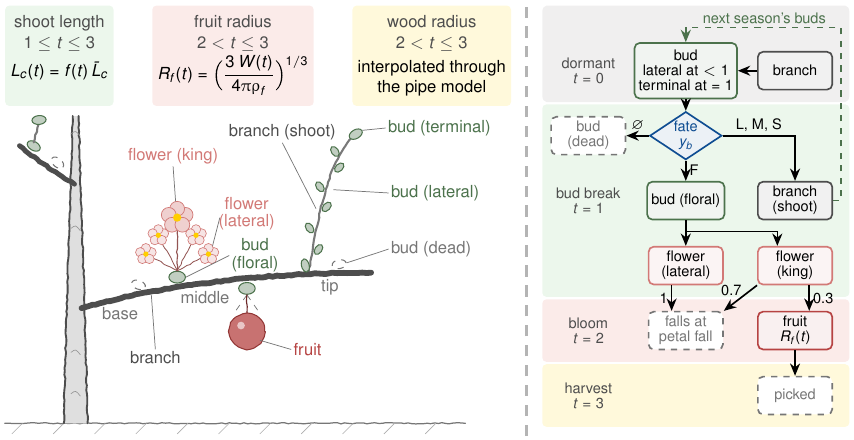}
  \caption{\textbf{Growth graph.} Starting from the bare tree in the dormant season ($t=0$), each bud $b$ draws its fate $y_b$ at bud break ($t=1$). At petal fall, after bloom ($t=2$), the lateral flowers drop and the king (central) flower sets a fruit with probability 0.3; fruits are picked at harvest ($t=3$). The size rules (top left) and their symbols are defined in the supplementary material.}
  \label{fig:growthgraph}
\end{figure}

\myparagraph{Growth positions and probabilities.}
Every organ is added at a position and with a probability that both depend on its parent (\cref{fig:growthgraph}). The parametric axial tree starts from the field reconstruction of the bare tree ($t=0$). 

\textit{Grow buds from branch.} A branch bears lateral buds at a density that decreases with the branch level: 1 for a primary branch, which grows on the trunk, 2 for a secondary branch, which grows on a primary branch, and so on. The density is 0.3, 0.2, and 0.1 buds per cm for branch levels 1, 2, and 3 and above, respectively. The buds are evenly spaced along the branch and arranged in a spiral phyllotaxis~\cite{prusinkiewicz1990algorithmic}. Details are given in the supplementary material.

\textit{Bud fate.} At bud break, each bud grows into a long, medium, or short shoot (a new branch of the current season) or a flower cluster, or dies. For a terminal bud, the probabilities depend on the length class (long, medium, or short) of its parent, following \citet{costes2008mapplet}. For a lateral bud, they depend on its position along the parent, inspired by the branching statistics of apple shoots~\cite{renton2006similarities}. Details are given in the supplementary material.

\section{Experiments}
\label{sec:experiments}

We first compare ARGO with real-to-sim pipelines on reconstructing the layout and geometry of the scene and of its individual trees (\cref{sec:layout-scene}). We then ablate the tree refinement (\cref{sec:ablation}) and show the physics and growth operators on reconstructed trees (\cref{sec:exp-physics}).

\begin{figure*}
  \centering
  \includegraphics[width=\linewidth]{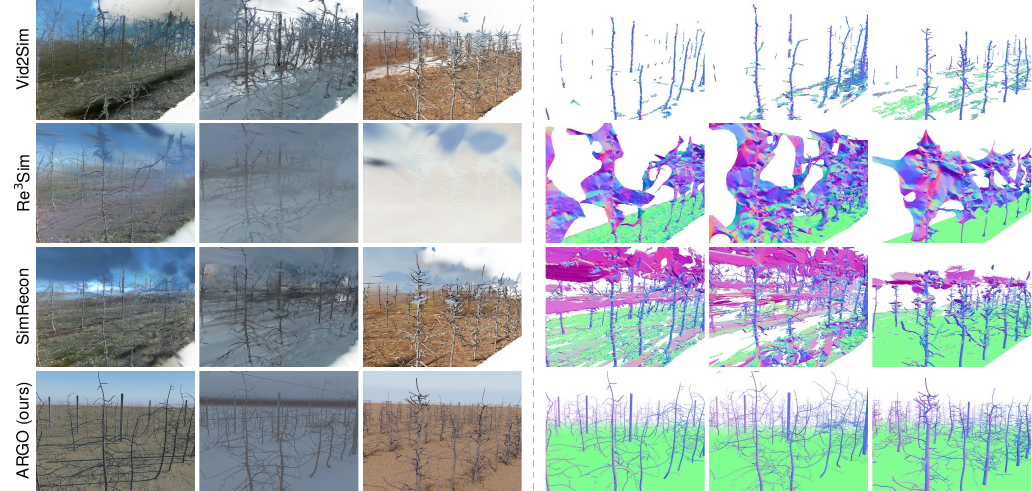}
  \caption{\textbf{Scene and surface normal renderings.} ARGO best preserves the complex geometry of the orchard, but is less photorealistic than the Gaussian-splatting baselines in close views.}
  \label{fig:views}
\end{figure*}

\begin{table*}
  \caption{\textbf{Scene geometry and rendering.} ARGO's scene is the closest to the true foreground geometry of o-sim, while the Gaussian-splatting baselines best reproduce the frames they are fitted to.}
  \label{tab:scene}
  \centering\small
  \resizebox{\ifdim\width>\linewidth\linewidth\else\width\fi}{!}{%
\begin{tabular}{@{}l cccc|ccc ccc ccc@{}}
\toprule
 & \multicolumn{4}{c|}{Foreground geometry, o-sim} & \multicolumn{3}{c}{Rendering, o-sim} & \multicolumn{3}{c}{Rendering, o-sunny} & \multicolumn{3}{c}{Rendering, o-snow} \\
\cmidrule(lr){2-5}\cmidrule(lr){6-8}\cmidrule(lr){9-11}\cmidrule(lr){12-14}
Method & CD (cm) $\downarrow$ & F1@1 $\uparrow$ & F1@5 $\uparrow$ & NC $\uparrow$ & PSNR $\uparrow$ & SSIM $\uparrow$ & LPIPS $\downarrow$ & PSNR $\uparrow$ & SSIM $\uparrow$ & LPIPS $\downarrow$ & PSNR $\uparrow$ & SSIM $\uparrow$ & LPIPS $\downarrow$ \\
\midrule
Vid2Sim~\cite{xie2025vid2sim} & 21.64 & 0.066 & 0.363 & 0.516 & 26.76 & 0.860 & 0.172 & 31.01 & 0.908 & 0.114 & 32.50 & 0.936 & 0.109 \\
Re$^3$Sim~\cite{han2026re3sim} & 7.45 & 0.121 & 0.595 & 0.538 & \textbf{27.50} & \textbf{0.907} & \textbf{0.110} & \textbf{31.56} & \textbf{0.928} & \textbf{0.109} & \textbf{33.77} & \textbf{0.952} & \textbf{0.098} \\
SimRecon~\cite{xia2026simrecon} & 16.15 & 0.064 & 0.393 & 0.538 & 26.02 & 0.868 & 0.154 & 28.93 & 0.887 & 0.183 & 30.35 & 0.917 & 0.171 \\
ARGO (ours) & \textbf{2.45} & \textbf{0.262} & \textbf{0.907} & \textbf{0.583} & 16.17 & 0.472 & 0.414 & 17.33 & 0.421 & 0.516 & 19.79 & 0.651 & 0.403 \\
\bottomrule
\end{tabular}}
\end{table*}

\subsection{Setup}
\label{sec:setup}
\myparagraph{Datasets.} We use three datasets of trellised apple orchards whose posts are 2.45\,m tall and 0.14\,m across. Two were recorded in commercial orchards in the dormant season by a field robot that drives along a row while its camera records video at 15\,fps. \textbf{Orchard-sunny} (o-sunny) has three rows with 1{,}418 frames, captured on a sunny day, and \textbf{Orchard-snow} (o-snow) has three rows with 1{,}620 frames, captured with snow on the ground. The field rows have no ground truth, and the height of their posts serves as the metric input. \textbf{Orchard-sim} (o-sim) is a synthetic row of 30 trees in 500 frames, rendered in Isaac Sim with the intrinsics of the field camera along a walk down the row. It provides ground-truth cameras, depth, and tree masks per frame, and the geometry and base position of every tree. Its trees were generated with L-TreeSim through randomization based on field measurements in other orchards. All frames are $1200\times1920$ pixels.

\myparagraph{Baselines.} We compare with three real-to-sim pipelines that reconstruct a scene from videos. \emph{Vid2Sim}~\cite{xie2025vid2sim} fits 3D Gaussian splatting (3DGS)~\cite{kerbl2023gaussian} for rendering and exports a TSDF mesh from it. \emph{Re$^3$Sim}~\cite{han2026re3sim} pairs a multi-view-stereo collision mesh with 3DGS. \emph{SimRecon}~\cite{xia2026simrecon} fits 2D Gaussian splatting (2DGS)~\cite{huang2024twodgs} with per-instance features, from which we export a TSDF mesh for comparison.

\myparagraph{Metrics.} We evaluate the layout of orchard rows, and the geometry and rendering of the whole scene and of individual trees. Specifically for \emph{Layout}, we report the count MAE, the mean absolute difference between the counted and the annotated numbers of trees or posts over the rows of a dataset. On o-sim, we also report the OSPA distance~\cite{schuhmacher2008ospa} with cutoffs of 5 and 10\,cm and the F1 of one-to-one matches within 10\,cm, following SceneRig~\cite{luo2026scenerig}. On real data, we manually count the trees and posts in the field video frames and in the orthographic renders of each pipeline's reconstructed scene. For \emph{Geometry}, we report the Chamfer distance (CD), the F1 at 1 and 5\,cm, and the normal consistency (NC), following MonoSDF~\cite{yu2022monosdf}, for the foreground of the scene and per tree on o-sim. For \emph{Rendering}, we report PSNR, SSIM, and LPIPS~\cite{zhang2018lpips} on full frames, and PSNR$^*$, SSIM$^*$, and LPIPS$^*$ on the pixels of the tree masks on o-sim~\cite{luo2026scenerig}.

\myparagraph{Implementation.} We use Isaac Sim 6.0.1~\cite{nvidia2025isaacsim} as the simulator, and the VLM behind every agent is Claude Opus 5.5~\cite{anthropic2026claude}. The tree refinement uses up to six views per tree and runs Adam with a learning rate of 0.02. In the physics model, an articulated tree has at most 240 links and is simulated with the TGS solver of PhysX at 240\,Hz.

\subsection{Scene and Tree Reconstruction}
\label{sec:layout-scene}

\begin{table*}[t]
\begin{minipage}[b]{0.485\textwidth}
  \caption{\textbf{Per-tree recovery on o-sim.} ARGO recovers the most accurate tree geometry, while the Gaussian-splatting baselines best match the appearance on the pixels of the ground-truth tree masks.}
  \label{tab:refine}
\end{minipage}\hfill
\begin{minipage}[b]{0.485\textwidth}
  \caption{\textbf{Ablation of the tree refinement on o-sim.} We ablate the differentiable optimization for tree refinement on the full-frame rendering and on the per-tree rendering and geometry.}
  \label{tab:ablation}
\end{minipage}\par
\begin{minipage}[t]{0.485\textwidth}
  \centering\small
  \resizebox{\linewidth}{!}{%
\begin{tabular}{@{}l cccc|ccc@{}}
\toprule
 & \multicolumn{4}{c|}{Geometry} & \multicolumn{3}{c}{Rendering} \\
\cmidrule(lr){2-5}\cmidrule(lr){6-8}
Method & CD (cm) $\downarrow$ & F1@1 $\uparrow$ & F1@5 $\uparrow$ & NC $\uparrow$ & PSNR$^*$ $\uparrow$ & SSIM$^*$ $\uparrow$ & LPIPS$^*$ $\downarrow$ \\
\midrule
Vid2Sim~\cite{xie2025vid2sim} & 9.84 & 0.078 & 0.434 & 0.517 & \textbf{21.65} & 0.831 & \textbf{0.013} \\
Re$^3$Sim~\cite{han2026re3sim} & 7.45 & 0.112 & 0.583 & 0.533 & 19.98 & \textbf{0.839} & 0.021 \\
SimRecon~\cite{xia2026simrecon} & 12.21 & 0.069 & 0.435 & 0.523 & 18.87 & 0.792 & 0.023 \\
ARGO (ours) & \textbf{2.42} & \textbf{0.268} & \textbf{0.926} & \textbf{0.575} & 11.80 & 0.109 & 0.043 \\
\bottomrule
\end{tabular}}
\end{minipage}\hfill
\begin{minipage}[t]{0.485\textwidth}
  \centering\small
  \setlength{\tabcolsep}{3.5pt}
  \resizebox{\linewidth}{!}{%
\begin{tabular}{@{}c@{\hspace{2pt}}c@{\hspace{2pt}}c|ccc|cccc@{}}
\toprule
 & & & \multicolumn{3}{c|}{Full frame (\cref{tab:scene})} & \multicolumn{4}{c}{Per tree (\cref{tab:refine})} \\
\cmidrule(lr){4-6}\cmidrule(lr){7-10}
$\mathcal{L}_{\mathrm{mask}}$ & $\mathcal{L}_{\mathrm{depth}}$ & $\mathcal{L}_{\mathrm{chamfer}}$ & PSNR $\uparrow$ & SSIM $\uparrow$ & LPIPS $\downarrow$ & PSNR$^*$ $\uparrow$ & SSIM$^*$ $\uparrow$ & LPIPS$^*$ $\downarrow$ & CD (cm) $\downarrow$ \\
\midrule
--  & --  & --  & 16.14 & 0.471 & \textbf{0.414} & 11.65 & 0.101 & 0.044 & \textbf{2.42} \\
$\checkmark$  &       &       & 16.16 & 0.471 & \textbf{0.414} & 11.78 & 0.105 & 0.044 & 2.45 \\
$\checkmark$  & $\checkmark$  &       & 16.16 & 0.471 & \textbf{0.414} & 11.78 & 0.106 & 0.044 & 2.45 \\
$\checkmark$  & $\checkmark$  & $\checkmark$  & \textbf{16.17} & \textbf{0.472} & \textbf{0.414} & \textbf{11.80} & \textbf{0.109} & \textbf{0.043} & \textbf{2.42} \\
\bottomrule
\end{tabular}}
\end{minipage}
\end{table*}

\begin{figure}[t]
  \centering
  \includegraphics[width=\linewidth]{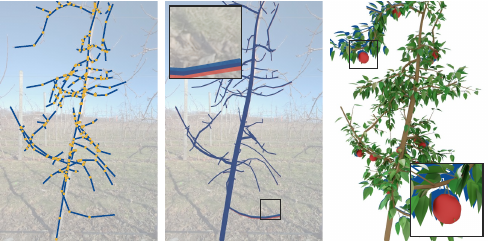}
  \vspace{-2mm}
  \caption{\textbf{Sag-free initialization and fruit load.} \emph{Left}: the links (blue) and joints (yellow) of one reconstructed tree. \emph{Middle}: the dormant tree at rest under gravity, with (blue) and without (red) the sag-free initialization. \emph{Right}: the tree at harvest under its apples (blue: without them).}
  \label{fig:physics}
  \includegraphics[width=\linewidth]{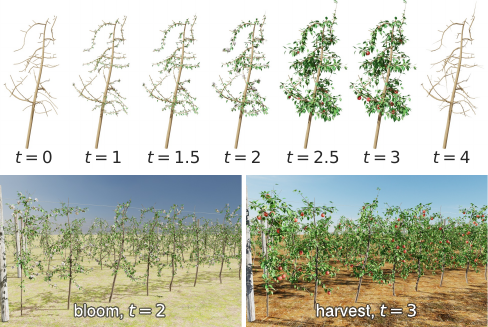}
  \vspace{-2mm}
  \caption{\textbf{Tree growth.} \emph{Top}: one reconstructed tree grown from its dormant state in the video ($t=0$) to the next season's dormant state ($t=4$). \emph{Bottom}: the scene of a row at bloom and at harvest.}
  \label{fig:growth}
  \vspace{-2mm}
\end{figure}

\myparagraph{Layout.} All four methods recover the tree and post counts with low errors, with a tree count MAE of at most two on rows of 30 to 34 trees (\cref{tab:layout}). ARGO achieves the most accurate placement on o-sim, with OSPA distances of 3.63\,cm and 4.19\,cm at the 5 and 10\,cm cutoffs, respectively. Its F1@10\,cm reaches 0.985, compared with 0.971 for Re$^3$Sim and 0.559 and 0.537 for Vid2Sim and SimRecon.

\myparagraph{Geometry.} ARGO achieves the best geometry scores on o-sim at both the scene and individual-tree levels (\cref{tab:scene,tab:refine}). For the scene foreground, it reduces the Chamfer distance from 7.45\,cm for the strongest baseline, Re$^3$Sim, to 2.45\,cm, and improves F1@5\,cm from 0.595 to 0.907. The same advantage holds for individual trees: ARGO achieves a Chamfer distance of 2.42\,cm and an F1@5\,cm of 0.926, compared with 7.45\,cm and 0.583 for Re$^3$Sim. These results are consistent with the qualitative comparisons in \cref{fig:views}: the baseline meshes miss, thicken, or merge thin branches, whereas ARGO's L-TreeSim representation better preserves their structure.

\myparagraph{Rendering.} The Gaussian-splatting baselines reproduce the input frames more faithfully across all three datasets (\cref{tab:scene}). For example, Re$^3$Sim achieves a PSNR of 27.50\,dB on o-sim, compared with 16.17\,dB for ARGO. This appearance gap persists when evaluation is restricted to the ground-truth tree masks (\cref{tab:refine}), where Vid2Sim achieves a PSNR$^*$ of 21.65\,dB versus 11.80\,dB for ARGO. The baselines directly optimize view-dependent Gaussians against the input images, while ARGO renders an explicit simulator scene with reconstructed geometry, materials, and lighting. ARGO therefore recovers more accurate geometry at both scales, but its appearance is less photorealistic.

\subsection{Ablation Study}
\label{sec:ablation}

We test each loss term of the differentiable optimization on o-sim (\cref{tab:ablation}). The full setting keeps the CD at 2.42\,cm and slightly raises the per-tree rendering scores, from a PSNR$^*$ of 11.65 to 11.80\,dB. The initial axial trees from skeletonization and completion thus already carry accurate geometry for each tree, and the differentiable optimization improves the overall result slightly.

\subsection{Physics and Growth}
\label{sec:exp-physics}
We apply the physics and growth models to one reconstructed scene, o-sunny row~3. On one of its trees, the sag-free initialization keeps the branch tips within 0.9\,mm of the reconstructed pose after 4\,s under gravity, against a sag of up to 5.5\,mm without it. Grown to harvest, the same tree lowers its tips by up to 21.9\,mm under its 15 apples (\cref{fig:physics}). \Cref{fig:growth} shows the reconstructed row grown from its dormant state in the video to harvest.

\section{Conclusion}
\label{sec:conclusion}
We presented ARGO, an agentic real-to-sim framework that reconstructs an orchard row from field video into a simulation-ready scene jointly modeling tree geometry, physics, and seasonal growth through L-TreeSim. On our benchmark orchard video, ARGO recovers the row layout and 3D tree geometry more accurately than state-of-the-art baselines. Current limitations are that our explicit mesh rendering is less photorealistic than Gaussian-splatting baselines, and that validating the physics and growth models requires field trials over a full season. Future work will close both gaps and extend ARGO to year-round sim-to-real training of orchard robots.

{
    \small
    \bibliographystyle{ieeenat_fullname}
    \bibliography{main}

@String(CVPR  = {CVPR})

@misc{luo2026scenerig,
  author       = {Rundong Luo and Yunong Liu and Di Cao and Matthew Tancik and Shyamal Buch and Colton Stearns and Wenqi Xian},
  title        = {{SceneRig}: An Agentic System for Simulation-Ready {3D} Scene Reconstruction from Single Images},
  howpublished = {arXiv:2610.28585},
  year         = {2026}
}

@misc{xia2026fire3d,
  author       = {Hongchi Xia and Tianhang Cheng and Wei-Chiu Ma and Shenlong Wang},
  title        = {{FIRE3D}: Feed-forward Interactive {3D} Scene Reconstruction Within A Minute},
  howpublished = {arXiv:2609.08848},
  year         = {2026}
}

@inproceedings{xie2025vid2sim,
  author    = {Ziyang Xie and Zhizheng Liu and Zhenghao Peng and Wayne Wu and Bolei Zhou},
  title     = {{Vid2Sim}: Realistic and Interactive Simulation from Video for Urban Navigation},
  booktitle = {CVPR},
  year      = {2025},
  doi       = {10.1109/cvpr52734.2025.00155}
}

@inproceedings{han2026re3sim,
  author    = {Xiaoshen Han and Junqiu Yu and Minghuan Liu and Yilun Chen and Xiaoyang Lyu and Yang Tian and Bolun Wang and Weinan Zhang and Jiangmiao Pang},
  title     = {{Re$^3$Sim}: Generating High-Fidelity Simulation Data via {3D}-Photorealistic Real-to-Sim for Robotic Manipulation},
  booktitle = {ICRA},
  year      = {2026},
  doi       = {10.1109/icra57385.2026.11695858}
}

@inproceedings{xia2026simrecon,
  author    = {Chong Xia and Kai Zhu and Zizhuo Wang and Fangfu Liu and Zhizheng Zhang and Yueqi Duan},
  title     = {{SimRecon}: {SimReady} Compositional Scene Reconstruction from Real Videos},
  booktitle = {CVPR},
  year      = {2026}
}

@misc{chen2026agenticreal2sim,
  author       = {Guanxiong Chen and Qianjun Xia and Jiawei Peng and Heng Zhang and Pengyu Jing and Bole Ma and others},
  title        = {Agentic {Real2Sim}: Physics-based World Modeling with Vision-Language Agents},
  howpublished = {arXiv:2607.19190},
  year         = {2026}
}

@inproceedings{yin2026viga,
  author    = {Shaofeng Yin and Jiaxin Ge and Zora Zhiruo Wang and Chenyang Wang and Xiuyu Li and Michael J. Black and Trevor Darrell and Angjoo Kanazawa and Haiwen Feng},
  title     = {Vision-as-Inverse-Graphics Agent via Interleaved Multimodal Reasoning},
  booktitle = {ECCV},
  year      = {2026},
  doi       = {10.1007/978-3-032-37464-6_30}
}

@misc{he2026seig,
  author       = {Guangzhao He and Rundong Luo and Wei-Chiu Ma and Hadar Averbuch-Elor},
  title        = {Thinking in {Blender}: Staged Executable Inverse Graphics with Vision-Language Models},
  howpublished = {arXiv:2606.02580},
  year         = {2026}
}

@misc{kim2026sceneconductor,
  author       = {Jeonghwan Kim and Yushi Lan and Yongwei Chen and Hieu Trung Nguyen and Chuanyu Pan and Xingang Pan},
  title        = {{SceneConductor}: {3D} Scene Generation from a Single Image with Multi-Agent Orchestration},
  howpublished = {arXiv:2606.08402},
  year         = {2026}
}

@inproceedings{xia2026sage,
  author    = {Hongchi Xia and Xuan Li and Zhaoshuo Li and Qianli Ma and Jiashu Xu and Ming-Yu Liu and Yin Cui and Tsung-Yi Lin and Wei-Chiu Ma and Shenlong Wang and Shuran Song and Fangyin Wei},
  title     = {{SAGE}: Scalable Agentic {3D} Scene Generation for Embodied {AI}},
  booktitle = {CVPR},
  year      = {2026}
}

@inproceedings{pfaff2026scenesmith,
  author    = {Nicholas Pfaff and Thomas Cohn and Sergey Zakharov and Rick Cory and Russ Tedrake},
  title     = {{SceneSmith}: Agentic Generation of Simulation-Ready Indoor Scenes},
  booktitle = {ICML},
  year      = {2026}
}

@inproceedings{hu2024scenecraft,
  author    = {Ziniu Hu and Ahmet Iscen and Aashi Jain and Thomas Kipf and Yisong Yue and David A. Ross and Cordelia Schmid and Alireza Fathi},
  title     = {{SceneCraft}: An {LLM} Agent for Synthesizing {3D} Scenes as {Blender} Code},
  booktitle = {ICML},
  year      = {2024}
}

@inproceedings{gu2025blendergym,
  author    = {Yunqi Gu and Ian Huang and Jihyeon Je and Guandao Yang and Leonidas Guibas},
  title     = {{BlenderGym}: Benchmarking Foundational Model Systems for Graphics Editing},
  booktitle = {CVPR},
  year      = {2025},
  doi       = {10.1109/cvpr52734.2025.01731}
}

@inproceedings{wen2025foundationstereo,
  author    = {Bowen Wen and Matthew Trepte and Joseph Aribido and Jan Kautz and Orazio Gallo and Stan Birchfield},
  title     = {{FoundationStereo}: Zero-Shot Stereo Matching},
  booktitle = {CVPR},
  year      = {2025},
  doi       = {10.1109/cvpr52734.2025.00495}
}

@inproceedings{lopes2024materialpalette,
  author    = {Ivan Lopes and Fabio Pizzati and Raoul de Charette},
  title     = {{Material Palette}: Extraction of Materials from a Single Image},
  booktitle = {CVPR},
  year      = {2024},
  doi       = {10.1109/cvpr52733.2024.00419}
}

@article{laine2020nvdiffrast,
  author  = {Samuli Laine and Janne Hellsten and Tero Karras and Yeongho Seol and Jaakko Lehtinen and Timo Aila},
  title   = {Modular Primitives for High-Performance Differentiable Rendering},
  journal = {ACM Trans. Graph.},
  volume  = {39},
  number  = {6},
  year    = {2020},
  doi     = {10.1145/3414685.3417861}
}

@inproceedings{lin2023hypercd,
  author    = {Fangzhou Lin and Yun Yue and Songlin Hou and Xuechu Yu and Yajun Xu and Kazunori D. Yamada and Ziming Zhang},
  title     = {Hyperbolic {Chamfer} Distance for Point Cloud Completion},
  booktitle = {ICCV},
  year      = {2023},
  doi       = {10.1109/iccv51070.2023.01342}
}

@inproceedings{zhu2022niceslam,
  author    = {Zihan Zhu and Songyou Peng and Viktor Larsson and Weiwei Xu and Hujun Bao and Zhaopeng Cui and Martin R. Oswald and Marc Pollefeys},
  title     = {{NICE-SLAM}: Neural Implicit Scalable Encoding for {SLAM}},
  booktitle = {CVPR},
  year      = {2022},
  doi       = {10.1109/cvpr52688.2022.01245}
}

@article{kerbl2023gaussian,
  author  = {Bernhard Kerbl and Georgios Kopanas and Thomas Leimk{\"u}hler and George Drettakis},
  title   = {{3D} {Gaussian} Splatting for Real-Time Radiance Field Rendering},
  journal = {ACM Trans. Graph.},
  volume  = {42},
  number  = {4},
  year    = {2023},
  doi     = {10.1145/3592433}
}

@inproceedings{huang2024twodgs,
  author    = {Binbin Huang and Zehao Yu and Anpei Chen and Andreas Geiger and Shenghua Gao},
  title     = {{2D} {Gaussian} Splatting for Geometrically Accurate Radiance Fields},
  booktitle = {SIGGRAPH},
  year      = {2024},
  doi       = {10.1145/3641519.3657428}
}

@inproceedings{mildenhall2020nerf,
  author    = {Ben Mildenhall and Pratul P. Srinivasan and Matthew Tancik and Jonathan T. Barron and Ravi Ramamoorthi and Ren Ng},
  title     = {{NeRF}: Representing Scenes as Neural Radiance Fields for View Synthesis},
  booktitle = {ECCV},
  year      = {2020},
  doi       = {10.1007/978-3-030-58452-8_24}
}

@misc{nvidia2025isaacsim,
  author = {{NVIDIA Corporation}},
  title  = {{NVIDIA Isaac Sim}},
  url    = {https://github.com/isaac-sim/IsaacSim},
  year   = {2026}
}

@misc{polyhaven,
  author = {{Poly Haven}},
  title  = {{Poly Haven}: The Public {3D} Asset Library},
  url    = {https://polyhaven.com},
  year   = {2026}
}

@misc{anthropic2026claude,
  author = {{Anthropic}},
  title  = {System Card: {Claude Opus 5.5}},
  url    = {https://www.anthropic.com/claude-opus-5-5-system-card},
  year   = {2026}
}

@article{livny2010automatic,
  author  = {Yotam Livny and Feilong Yan and Matt Olson and Baoquan Chen and Hao Zhang and Jihad El-Sana},
  title   = {Automatic Reconstruction of Tree Skeletal Structures from Point Clouds},
  journal = {ACM Trans. Graph.},
  volume  = {29},
  number  = {6},
  year    = {2010},
  doi     = {10.1145/1882261.1866177}
}

@article{du2019adtree,
  author  = {Shenglan Du and Roderik Lindenbergh and Hugo Ledoux and Jantien Stoter and Liangliang Nan},
  title   = {{AdTree}: Accurate, Detailed, and Automatic Modelling of Laser-Scanned Trees},
  journal = {Remote Sensing},
  volume  = {11},
  number  = {18},
  pages   = {2074},
  year    = {2019},
  doi     = {10.3390/rs11182074}
}

@article{liu2021treepartnet,
  author  = {Yanchao Liu and Jianwei Guo and Bedrich Benes and Oliver Deussen and Xiaopeng Zhang and Hui Huang},
  title   = {{TreePartNet}: Neural Decomposition of Point Clouds for {3D} Tree Reconstruction},
  journal = {ACM Trans. Graph.},
  volume  = {40},
  number  = {6},
  year    = {2021},
  doi     = {10.1145/3478513.3480486}
}

@article{stava2014inverse,
  author  = {Ondrej Stava and S{\"o}ren Pirk and Julian Kratt and Baoquan Chen and Radom{\'\i}r M{\v e}ch and Oliver Deussen and Bedrich Benes},
  title   = {Inverse Procedural Modelling of Trees},
  journal = {Comput. Graph. Forum},
  volume  = {33},
  number  = {6},
  pages   = {118--131},
  year    = {2014},
  doi     = {10.1111/cgf.12282}
}

@article{qiu2024appleqsm,
  author  = {Tian Qiu and Tao Wang and Tao Han and Kaspar Kuehn and Lailiang Cheng and Cheng Meng and Xiangtao Xu and Kenong Xu and Yu Jiang},
  title   = {{AppleQSM}: Geometry-Based {3D} Characterization of Apple Tree Architecture in Orchards},
  journal = {Plant Phenomics},
  volume  = {6},
  pages   = {0179},
  year    = {2024},
  doi     = {10.34133/plantphenomics.0179}
}

@inproceedings{qiu2024real2sim,
  author    = {Tian Qiu and Alan Zoubi and Nikolai Spine and Lailiang Cheng and Yu Jiang},
  title     = {{(Real2Sim)$^{-1}$}: {3D} Branch Point Cloud Completion for Robotic Pruning in Apple Orchards},
  booktitle = {IROS},
  year      = {2024},
  doi       = {10.1109/iros58592.2024.10803058}
}

@article{costes2008mapplet,
  author  = {Evelyne Costes and Colin Smith and Michael Renton and Yann Gu{\'e}don and Przemyslaw Prusinkiewicz and Christophe Godin},
  title   = {{MAppleT}: Simulation of Apple Tree Development Using Mixed Stochastic and Biomechanical Models},
  journal = {Functional Plant Biology},
  volume  = {35},
  number  = {10},
  pages   = {936--950},
  year    = {2008},
  doi     = {10.1071/FP08081}
}

@article{fiser2017imapple,
  author  = {M. Fi{\v s}er and J. Ravi and B. Benes and B. Shi and P. Hirst},
  title   = {{IMapple}: A Source-Sink Developmental Model for `{Golden Delicious}' Apple Trees},
  journal = {Acta Horticulturae},
  volume  = {1160},
  pages   = {51--60},
  year    = {2017},
  doi     = {10.17660/ActaHortic.2017.1160.8}
}

@article{lopez2008lpeach,
  author  = {Gerardo Lopez and Romeo R. Favreau and Colin Smith and Evelyne Costes and Przemyslaw Prusinkiewicz and Theodore M. DeJong},
  title   = {Integrating Simulation of Architectural Development and Source--Sink Behaviour of Peach Trees by Incorporating {Markov} Chains and Physiological Organ Function Submodels into {L-PEACH}},
  journal = {Functional Plant Biology},
  volume  = {35},
  number  = {10},
  pages   = {761--771},
  year    = {2008},
  doi     = {10.1071/fp08039}
}

@article{forshey1989relationship,
  author  = {C. G. Forshey and D. C. Elfving},
  title   = {The Relationship Between Vegetative Growth and Fruiting in Apple Trees},
  journal = {Horticultural Reviews},
  volume  = {11},
  pages   = {229--287},
  year    = {1989},
  doi     = {10.1002/9781118060841.ch7}
}

@article{shinozaki1964pipe,
  author  = {Kichiro Shinozaki and Kyoji Yoda and Kazuo Hozumi and Tatuo Kira},
  title   = {A Quantitative Analysis of Plant Form---The Pipe Model Theory. {I}. {B}asic Analyses},
  journal = {Japanese Journal of Ecology},
  volume  = {14},
  number  = {3},
  pages   = {97--105},
  year    = {1964},
  doi     = {10.18960/seitai.14.3_97}
}

@book{prusinkiewicz1990algorithmic,
  author    = {Przemyslaw Prusinkiewicz and Aristid Lindenmayer},
  title     = {The Algorithmic Beauty of Plants},
  publisher = {Springer},
  year      = {1990},
  doi       = {10.1007/978-1-4613-8476-2}
}

@article{pirk2014windy,
  author  = {S{\"o}ren Pirk and Till Niese and Torsten H{\"a}drich and Bedrich Benes and Oliver Deussen},
  title   = {Windy Trees: Computing Stress Response for Developmental Tree Models},
  journal = {ACM Trans. Graph.},
  volume  = {33},
  number  = {6},
  year    = {2014},
  doi     = {10.1145/2661229.2661252}
}

@article{quigley2018realtime,
  author  = {Ed Quigley and Yue Yu and Jingwei Huang and Winnie Lin and Ronald Fedkiw},
  title   = {Real-Time Interactive Tree Animation},
  journal = {IEEE Trans. Vis. Comput. Graph.},
  volume  = {24},
  number  = {5},
  pages   = {1717--1727},
  year    = {2018},
  doi     = {10.1109/tvcg.2017.2661308}
}

@book{gere1997mechanics,
  author    = {James M. Gere and Stephen P. Timoshenko},
  title     = {Mechanics of Materials},
  publisher = {PWS Publishing},
  edition   = {4th},
  year      = {1997}
}

@article{fritsch1980monotone,
  author  = {Frederick N. Fritsch and Ralph E. Carlson},
  title   = {Monotone Piecewise Cubic Interpolation},
  journal = {SIAM Journal on Numerical Analysis},
  volume  = {17},
  number  = {2},
  pages   = {238--246},
  year    = {1980},
  doi     = {10.1137/0717021}
}

@inproceedings{kato2018nmr,
  title     = {Neural {3D} Mesh Renderer},
  author    = {Kato, Hiroharu and Ushiku, Yoshitaka and Harada, Tatsuya},
  booktitle = {CVPR},
  year      = {2018},
  doi       = {10.1109/cvpr.2018.00411}
}

@inproceedings{liu2019softras,
  title     = {{Soft Rasterizer}: A Differentiable Renderer for Image-based {3D} Reasoning},
  author    = {Liu, Shichen and Li, Tianye and Chen, Weikai and Li, Hao},
  booktitle = {ICCV},
  year      = {2019},
  doi       = {10.1109/iccv.2019.00780}
}

@inproceedings{fan2017pointset,
  title     = {A Point Set Generation Network for {3D} Object Reconstruction from a Single Image},
  author    = {Fan, Haoqiang and Su, Hao and Guibas, Leonidas},
  booktitle = {CVPR},
  year      = {2017},
  doi       = {10.1109/cvpr.2017.264}
}

@inproceedings{marks2025difts,
  title     = {Tree Skeletonization from {3D} Point Clouds by Denoising Diffusion},
  author    = {Marks, Elias Ariel and Nunes, Lucas and Magistri, Federico and Sodano, Matteo and Marcuzzi, Rodrigo and Zimmermann, Lars and Behley, Jens and Stachniss, Cyrill},
  booktitle = {ICCV},
  year      = {2025},
  doi       = {10.1109/iccv51701.2025.02563}
}

@misc{munn2026orchardbench,
  title        = {{OrchardBench}: A Physically-Grounded, {GPU}-Parallel Apple-Orchard Simulation Benchmark for Agricultural Robotics},
  author       = {Munn, Humphrey},
  howpublished = {arXiv:2607.06337},
  year         = {2026}
}

@inproceedings{twigg2011sagfree,
  author    = {Christopher D. Twigg and Zoran Ka{\v c}i{\'c}-Alesi{\'c}},
  title     = {Optimization for Sag-Free Simulations},
  booktitle = {SCA},
  year      = {2011},
  doi       = {10.1145/2019406.2019437}
}

@article{hsu2022sagfree,
  author  = {Jerry Hsu and Nghia Truong and Cem Yuksel and Kui Wu},
  title   = {A General Two-Stage Initialization for Sag-Free Deformable Simulations},
  journal = {ACM Trans. Graph.},
  volume  = {41},
  number  = {4},
  year    = {2022},
  doi     = {10.1145/3528223.3530165}
}

@article{lakso1995expolinear,
  author  = {Lakso, Alan N. and Corelli Grappadelli, Luca and Barnard, John and Goffinet, Martin C.},
  title   = {An Expolinear Model of the Growth Pattern of the Apple Fruit},
  journal = {Journal of Horticultural Science},
  volume  = {70},
  number  = {3},
  pages   = {389--394},
  year    = {1995},
  doi     = {10.1080/14620316.1995.11515308}
}

@inproceedings{prusinkiewicz1993animation,
  author    = {Prusinkiewicz, Przemyslaw and Hammel, Mark S. and Mjolsness, Eric},
  title     = {Animation of Plant Development},
  booktitle = {SIGGRAPH},
  year      = {1993},
  doi       = {10.1145/166117.166161}
}

@article{renton2006similarities,
  author  = {Renton, Michael and Gu{\'e}don, Yann and Godin, Christophe and Costes, Evelyne},
  title   = {Similarities and Gradients in Growth Unit Branching Patterns during Ontogeny in `{Fuji}' Apple Trees: A Stochastic Approach},
  journal = {Journal of Experimental Botany},
  volume  = {57},
  number  = {12},
  pages   = {3131--3143},
  year    = {2006},
  doi     = {10.1093/jxb/erl075}
}

@inproceedings{yu2022monosdf,
  title     = {{MonoSDF}: Exploring Monocular Geometric Cues for Neural Implicit Surface Reconstruction},
  author    = {Yu, Zehao and Peng, Songyou and Niemeyer, Michael and Sattler, Torsten and Geiger, Andreas},
  booktitle = {NeurIPS},
  year      = {2022},
  doi       = {10.52202/068431-1814}
}

@article{schuhmacher2008ospa,
  title   = {A Consistent Metric for Performance Evaluation of Multi-Object Filters},
  author  = {Schuhmacher, Dominic and Vo, Ba-Tuong and Vo, Ba-Ngu},
  journal = {IEEE Transactions on Signal Processing},
  volume  = {56},
  number  = {8},
  pages   = {3447--3457},
  year    = {2008},
  doi     = {10.1109/tsp.2008.920469}
}

@article{bergou2008der,
  author  = {Mikl{\'o}s Bergou and Max Wardetzky and Stephen Robinson and Basile Audoly and Eitan Grinspun},
  title   = {Discrete Elastic Rods},
  journal = {ACM Trans. Graph.},
  volume  = {27},
  number  = {3},
  pages   = {63:1--63:12},
  year    = {2008},
  doi     = {10.1145/1360612.1360662}
}

@inproceedings{spillmann2007corde,
  author    = {Jonas Spillmann and Matthias Teschner},
  title     = {{CoRdE}: {Cosserat} Rod Elements for the Dynamic Simulation of One-Dimensional Elastic Objects},
  booktitle = {SCA},
  year      = {2007}
}

@inproceedings{thomas2017stonesoup,
  title     = {An Open Source Framework for Tracking and State Estimation ({`Stone Soup'})},
  author    = {Thomas, Paul A. and Barr, Jordi and Balaji, Bhashyam and White, Kruger},
  booktitle = {Signal Processing, Sensor/Information Fusion, and Target Recognition XXVI},
  year      = {2017},
  doi       = {10.1117/12.2266249}
}

@inproceedings{zhang2018lpips,
  title     = {The Unreasonable Effectiveness of Deep Features as a Perceptual Metric},
  author    = {Zhang, Richard and Isola, Phillip and Efros, Alexei A. and Shechtman, Eli and Wang, Oliver},
  booktitle = CVPR,
  year      = {2018},
  doi       = {10.1109/cvpr.2018.00068}
}

@inproceedings{huang2026sparcs,
  author    = {Wei-Cheng Huang and Jiaheng Han and Xiaohan Ye and Zherong Pan and Kris Hauser},
  title     = {Simulation-Ready Cluttered Scene Estimation via Physics-aware Joint Shape and Pose Optimization},
  booktitle = {RSS},
  year      = {2026},
  doi       = {10.15607/rss.2026.xxii.174}
}

@inproceedings{wang2026tabletopgen,
  author    = {Ziqian Wang and Yonghao He and Licheng Yang and Wei Zou and Hongxuan Ma and Liu Liu and Wei Sui and Yuxin Guo and Hu Su},
  title     = {{TabletopGen}: Tabletop Scene Generation and Interactive Simulation for Robotic Manipulation},
  booktitle = {ECCV},
  year      = {2026},
  doi       = {10.1007/978-3-032-37281-9_6}
}

@incollection{aubry2015trees,
  author    = {Jean-Marie Aubry and Xiao Xian},
  title     = {Fast Implicit Simulation of Flexible Trees},
  booktitle = {Mathematical Progress in Expressive Image Synthesis II},
  editor    = {Hiroyuki Ochiai and Ken Anjyo},
  publisher = {Springer},
  pages     = {47--61},
  year      = {2015},
  doi       = {10.1007/978-4-431-55483-7_5}
}

@inproceedings{li2025stressful,
  author    = {Bosheng Li and Nikolas Schwarz and Wojtek Palubicki and S{\"o}ren Pirk and Dominik L. Michels and Bedrich Benes},
  title     = {Stressful Tree Modeling: Breaking Branches with Strands},
  booktitle = {SIGGRAPH},
  year      = {2025},
  doi       = {10.1145/3721238.3730745}
}

@article{ishii2022strain,
  author  = {Kenta Ishii and Kazuhiro Fujisaki and Kazuhiko Sasagawa and Takeshi Moriwaki},
  title   = {Strain Analysis of Fruit Tree Branch Under Large Deflection Considering Flexural Deformation Characteristics},
  journal = {Journal of Biomechanical Science and Engineering},
  volume  = {17},
  number  = {1},
  pages   = {21\char45 00092},
  year    = {2022},
  doi     = {10.1299/jbse.21-00092}
}
}

\clearpage
\setcounter{section}{0}
\setcounter{equation}{0}
\setcounter{figure}{0}
\setcounter{table}{0}
\renewcommand{\theequation}{S\arabic{equation}}
\renewcommand{\thefigure}{S\arabic{figure}}
\renewcommand{\thetable}{S\arabic{table}}
\renewcommand{\thealgorithm}{S\arabic{algorithm}}
\renewcommand{\thelstlisting}{S\arabic{lstlisting}}
\renewcommand{\theHsection}{supp.\arabic{section}}
\renewcommand{\theHequation}{supp.\arabic{equation}}
\renewcommand{\theHfigure}{supp.\arabic{figure}}
\renewcommand{\theHtable}{supp.\arabic{table}}
\renewcommand{\dblfloatpagefraction}{0.85}
\makeatletter
\setlength{\@dblfptop}{0pt}
\setlength{\@dblfpsep}{\dblfloatsep}
\setlength{\@dblfpbot}{0pt plus 1fil}
\let\arxiv@setcounter\setcounter
\renewcommand{\setcounter}[2]{\ifstrequal{#1}{page}{\global\let\setcounter\arxiv@setcounter}{\arxiv@setcounter{#1}{#2}}}
\makeatother
\clearpage
\setcounter{page}{1}
\maketitlesupplementary

\section{Supplementary Material Overview}
\label{sec:supp-overview}
In this supplementary material, we provide the details of ARGO and additional results. It is organized as follows:
\begin{itemize}
    \item \Cref{sec:supp-construction} provides more details on the 3D reconstruction and the agentic scene construction.
    \item \Cref{sec:supp-ltreesim} provides more details on L-TreeSim: the parametric axial tree, the physics model, and the growth model.
    \item \Cref{sec:supp-setup} describes the experimental setup details: the datasets, the execution of the baselines, the metrics, and the implementation details.
    \item \Cref{sec:supp-results} provides more experimental results.
\end{itemize}
Table, figure, and equation numbers without the prefix S refer to the main paper, and section numbers refer to this document.

\section{Details of Scene Construction}
\label{sec:supp-construction}
\subsection{Stereo Pairing and Point Cloud Fusion}
\label{sec:supp-recon}

\myparagraph{Stereo pairs.} SfM registers every second frame of a row, and the frames in between are then localized in the resulting SfM model, which gives every frame a camera pose. Let $\tilde{\mathbf{R}}_i$ and $\tilde{\mathbf{C}}_i$ be the world-to-camera rotation and the center that SfM estimates for registered frame $i$, and $\bar d_i$ the median depth of the SfM points seen in frame $i$. For a later frame $j$, the baseline $\mathbf{b}_{ij}$, the baseline-to-depth ratio $\lambda_{ij}$, and the angle $\theta_{ij}$ between the two orientations are
\begin{equation}
\begin{gathered}
  \mathbf{b}_{ij}=\tilde{\mathbf{C}}_j-\tilde{\mathbf{C}}_i,\qquad \lambda_{ij}=\frac{\|\mathbf{b}_{ij}\|}{\bar d_i},\\
  \theta_{ij}=\arccos\frac{\mathrm{tr}\big(\tilde{\mathbf{R}}_j\tilde{\mathbf{R}}_i^{\top}\big)-1}{2}.
\end{gathered}
  \label{eq:pairterms}
\end{equation}
Frame $i$ is paired with the candidate whose ratio is closest to the target $\lambda^{\star}$, within a frame window and a limit on the change of the camera pose,
\begin{equation}
\begin{gathered}
  j^{\star}(i)=\operatorname*{arg\,min}_{j\in\mathcal{N}(i)}\ \big|\lambda_{ij}-\lambda^{\star}\big|,\\
  \mathcal{N}(i)=\Big\{j:\ i<j\le i+n_{\mathrm{f}},\ \ \theta_{ij}\le\theta_{\max},\\
  \big|\mathbf{e}_3^{\top}\tilde{\mathbf{R}}_i\,\mathbf{b}_{ij}\big|\le\tfrac12\,\|\mathbf{b}_{ij}\|,\ \ \big|\lambda_{ij}-\lambda^{\star}\big|<\tfrac12\lambda^{\star}\Big\},
\end{gathered}
  \label{eq:pair}
\end{equation}
where $\mathbf{e}_3=(0,0,1)^{\top}$, and a frame with no candidate stays unpaired. The target ratio $\lambda^{\star}$, the frame window $n_{\mathrm{f}}$, and the angle limit $\theta_{\max}$ are set to work with our field imaging system, and \cref{tab:supp-settings} lists their values.

\myparagraph{Valid pixels for depth map back-projection.} Let $\mathrm{disp}_i(\mathbf{p})$ be the disparity at a pixel $\mathbf{p}$ inside the rectified left frame of pair $i$, and $\mathcal{W}^{\mathrm{sky}}_i$ the sky pixels of this frame, which are blue and bright and whose viewing ray does not point at the ground. The valid pixels of \cref{eq:backproject} are
\begin{equation}
\begin{gathered}
  \mathcal{W}_i=\Big\{\mathbf{p}\notin\mathcal{W}^{\mathrm{sky}}_i:\ \ \mathrm{disp}_i(\mathbf{p})>0.3,\\
  \big\|\nabla\mathrm{disp}_i(\mathbf{p})\big\|<1.5,\ \ D_i(\mathbf{p})<9\,\mathrm{m}\Big\},
\end{gathered}
  \label{eq:valid}
\end{equation}
where the depth is $D_i(\mathbf{p})=f_i\,b_i/\mathrm{disp}_i(\mathbf{p})$, with $f_i$ the focal length in $\mathbf{K}_i$ and $b_i=\|\mathbf{b}_{ij^{\star}(i)}\|$ the baseline of the pair. These values are set to make sure that only foreground points near the captured field row are fused.

\myparagraph{Metric scale recovery.} The fused point cloud and the camera centers are scaled by a factor $s$ according to the field measurement of the post height,
\begin{equation}
  s=\frac{h_{\mathrm{post}}}{\operatorname{median}_{u}\tilde h_{u}},
  \label{eq:scale}
\end{equation}
where $h_{\mathrm{post}}$ is the known post height and $\tilde h_{u}$ is the height of post $u$ in the fused point cloud in SfM units.

\subsection{Agents: Tools, Verification, and Prompts}
\label{sec:supp-agents}
The three agents run the same generator-verifier loop (\cref{alg:agent}).

\begin{figure*}[t]
  \centering
  \includegraphics[width=\linewidth]{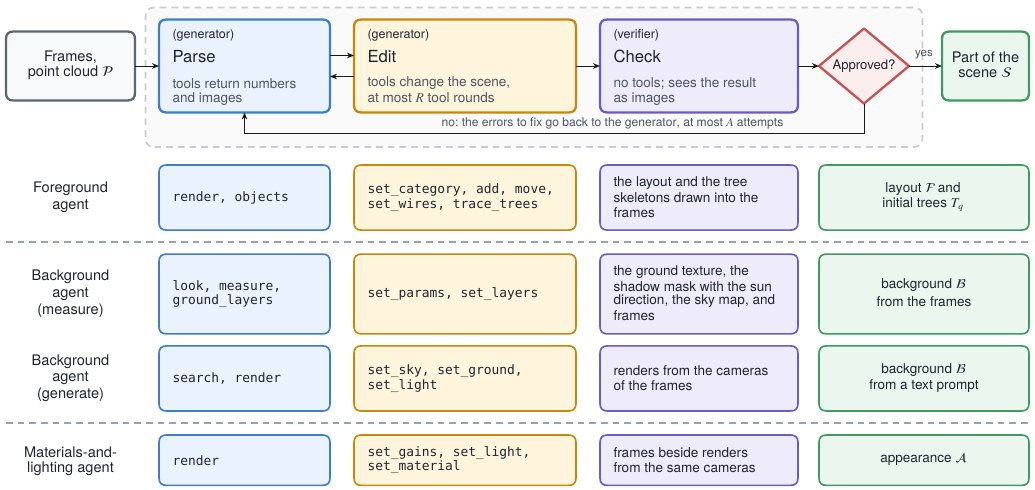}
  \caption{\textbf{Loop and key tools of the agents.} \emph{Top}: the generator-verifier loop that the three agents share. \emph{Below}: for each agent, the key tools that parse the input or edit the scene, and what the verifier sees. The background agent has two modes: it parses the background from the frames (measure), or it composes one from a text prompt (generate).}
  \label{fig:supp-tools}
\end{figure*}

\begin{algorithm}[!ht]
\caption{Generator-verifier loop of an agent}
\label{alg:agent}
\small
\begin{algorithmic}[1]
\Require frames, point cloud $\mathcal{P}$, scene $\mathcal{S}$, tools, $A$ attempts, $R$ tool rounds
\Ensure the part of the scene that the agent builds
\State $f\gets\varnothing$
\For{$a=1,\dots,A$}
  \State start a generator session (system prompt, tools, $f$)
  \For{$r=1,\dots,R$}
    \State the VLM reads the last tool results and calls tools
    \State each tool parses the input or edits $\mathcal{S}$
    \State \textbf{if} the VLM ends the session \textbf{then break}
  \EndFor
  \State $J\gets$ images of $\mathcal{S}$ in the frames
  \State $(\textit{approved},\,f)\gets\mathrm{Verifier}(J)$
  \State keep the best attempt so far as $\mathcal{S}^{\star}$
  \State \textbf{if} \textit{approved} \textbf{then break}
\EndFor
\State \Return $\mathcal{S}^{\star}$
\end{algorithmic}
\end{algorithm}

\myparagraph{Generator and verifier.} The generator has the tools to parse and edit the scene (\cref{fig:supp-tools}). The verifier sees the generator's summary and the result as images, and it returns a verdict with a list of the errors to fix, with which a rejected result is returned to the generator for revision. 

\myparagraph{Tools.} \Cref{fig:supp-tools} shows the key tools of each agent and what its verifier sees, and \cref{tab:supp-tooldesc} briefly describes each of them.
\myparagraph{Prompts.} Each generator and each verifier receives a fixed system prompt. The prompt of a generator has four parts: (i) the task of the agent; (ii) the edits that it should make (e.g., add or move a tree), based on the frames and on the measurements that the tools return; (iii) a suggested order in which to use the tools; and (iv) the summary that it gives when it ends. The prompt of a verifier describes the images that it receives and lists the errors for which it should reject a result, which are limited to those that the generator can fix with its tools, such as a post drawn on a trunk or an over-exposed render. The verifier replies with its verdict, a checklist of requirements, the images that show a problem, and suggested fixes.

\begin{table*}[t]
  \caption{\textbf{Description of the key agent tools.} Each agent uses tools that parse the input or edit the scene, as in \cref{fig:supp-tools}.}
  \label{tab:supp-tooldesc}
  \centering\footnotesize\setlength{\tabcolsep}{4pt}
\begin{tabular}{@{}l l l >{\raggedright\arraybackslash}p{0.64\linewidth}@{}}
\toprule
Agent & Type & Tool & What it does \\
\midrule
Foreground & Parse & \texttt{render} & draws the current layout, and the tree skeletons once they are extracted, into frames spread along the row (images) \\
 &  & \texttt{objects} & lists every foreground candidate (a peak of the histogram along the row or a straight gray segment) with its measurements and a crop of a frame (images) \\
 & Edit & \texttt{set\_category} & labels each candidate as a tree, as part of the infrastructure $\mathcal{F}$, or as neither \\
 &  & \texttt{add}, \texttt{move} & adds a candidate that the histogram missed at a position along the row; moves a misplaced candidate and measures it again \\
 &  & \texttt{set\_wires} & keeps the wire heights among the peaks of the histogram of point heights along the row line \\
 &  & \texttt{trace\_trees} & runs the skeletonization and the completion (\cref{sec:supp-skeleton}) on every candidate labeled as a tree \\ \midrule
Background & Parse & \texttt{look} & shows frames with the sky mask under the current color thresholds and with the foreground masked out (images) \\
(measure) &  & \texttt{measure} & measures the ground mesh, the ground texture, the shadow mask, and the sky map under the current settings (images) \\
 &  & \texttt{ground\_layers} & clusters the colors of the ground texture into classes and reports their share of the ground and their coherence (image) \\
 & Edit & \texttt{set\_params} & sets the color thresholds that separate the sky pixels from the ground pixels, the sun direction or no sun, and the shadow removal \\
 &  & \texttt{set\_layers} & categorizes the color classes into the base ground and the covers that lie on it, such as snow \\ \addlinespace
Background & Parse & \texttt{search} & searches Poly Haven for sky or ground assets by their attributes and previews them (images) \\
(generate) &  & \texttt{render} & renders the row on the current background from cameras of the frames (images) \\
 & Edit & \texttt{set\_sky} & sets the sky map; a sun light is placed where the map has a sun \\
 &  & \texttt{set\_ground} & assigns a ground asset to all layers of the ground or to the layers named \\
 &  & \texttt{set\_light} & sets the strength of the sky light and the strength and direction of the sun \\ \midrule
Materials & Parse & \texttt{render} & renders the scene from the cameras of six frames, shows each render beside its frame, and reports the color errors of the sky and the ground (images) \\
and lighting & Edit & \texttt{set\_gains} & sets the brightness and tint of the sky map and of the ground materials \\
 &  & \texttt{set\_light} & sets the strength of the sky light and the strength, direction, and angular size of the sun \\
 &  & \texttt{set\_material} & sets the color, roughness, and specular level of the foreground objects (the bark or the posts) or of one ground layer \\
\bottomrule
\end{tabular}
\end{table*}

\subsection{Tree Skeletonization and Completion}
\label{sec:supp-skeleton}
\begin{figure}[t]
  \centering
  \includegraphics[width=\linewidth]{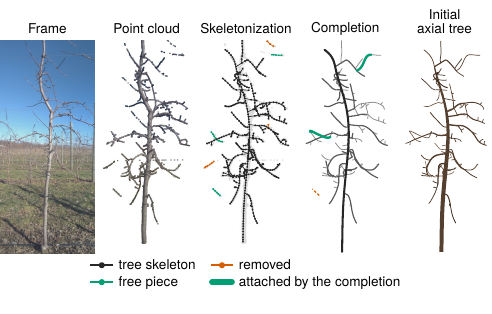}
  \caption{\textbf{Initial axial tree of one tree from skeletonization and completion.} The free pieces are passed to the completion stage and are either attached or removed.}
  \label{fig:supp-tree-steps}
\end{figure}

\Cref{alg:treeinit} lists the steps of the skeletonization and the completion, and \cref{fig:supp-tree-steps} shows one tree at each step.

\begin{algorithm}[!ht]
\caption{Initial axial tree of one tree}
\label{alg:treeinit}
\small
\begin{algorithmic}[1]
\Require frames, $\mathcal{P}$, $\mathcal{F}$, base position of tree $q$
\Ensure initial axial tree $T_q$ with $\mathcal{G}_k=(\mathbf{P}_k,\mathbf{r}_k)$
\Statex $\bar w(\cdot)\ge w_{\min}$: the mean wood coverage $w_v$ (\cref{sec:supp-refine}) along $\cdot$ is at least $w_{\min}$ in at least 2 views $v$
\LState{$\mathcal{P}_q\gets$ points of $\mathcal{P}\setminus\mathcal{F}$ in the slice of $q$ (up to the midpoints to its neighbors), within 1.2\,m of the row line and $>0.10$\,m above the ground, on a 1\,cm grid}
\Statex \rule{0pt}{1.35\baselineskip}\textit{Skeletonization}
\LState{pieces $\gets$ components of $\mathcal{P}_q$ linked at $<3.5$\,cm, with $\ge6$ points}
\LState{basic units $\gets$ components of each piece per 3\,cm of geodesic distance $d$ from its lowest point}
\LState{node of a unit $\gets$ mean of its points}
\LState{parent of a node $\gets$ a linked node of smaller $d$, else the nearest within 12\,cm (the root of a piece is its node at $d=0$)}
\LState{tree skeleton $\gets$ the piece rooted nearest to the base of $q$}
\For{each other piece, largest first}
  \LState{bridge $b$ from its root to one of the 5 nearest nodes of the skeleton: accept if $|b|\le0.6$\,m, turn $\le70^\circ$, and $\bar w(b)\ge0.5$}
  \LState{else free piece if $\bar w(\text{piece})\ge0.3$, else remove}
\EndFor
\LState{join the free pieces that end within 0.15\,m of the skeleton}
\LState{continue the trunk through each free piece above its end by a bridge $b$ with $|b|\le0.5$\,m, turn $\le35^\circ$, and $\bar w(b)\ge0.5$, if the piece leads on within $60^\circ$ of the trunk}
\LState{$\{\mathbf{P}_k\}\gets$ the trunk (from the base) and the branches (the other children at each junction), smoothed, with the trunk fitted by a cubic B-spline with a knot every 0.4\,m}
\Statex \rule{0pt}{1.35\baselineskip}\textit{Completion}
\Repeat
  \LState{\label{line:treeinit-attach}attach each free piece, longest first, by a cubic Hermite curve at $\arg\min c$, with $g\le0.35$\,m and \\ $c=g/0.10\,\mathrm{m}+a/20^\circ+5\max(\varrho-0.9,\,0)$}
\Until{no piece attaches}
\LState{remove the remaining free pieces}
\LState{$r_{\mathrm{trunk}}\gets\tfrac12\,Q_{30}$ of the trunk widths in 5\,cm slabs at 0.2--0.6\,m, a width being $(Q_{95}-Q_{5})/0.9$ of the points along the row}
\LState{$\mathbf{r}_k\gets$ pipe model (\cref{eq:thickness-concise})}
\State \Return $T_q$
\Statex turn: angle between a bridge and the direction of the piece or trunk that it continues. $g$: gap to the tree. $a$: angle by which the insertion angle leaves $20^\circ$--$110^\circ$. $\varrho$: radius of the piece over that of the bearing wood. $Q_n$: $n$th percentile.
\end{algorithmic}
\end{algorithm}

\myparagraph{Skeletonization.} The skeletonization turns the points of a tree into its tree skeleton in five steps (\cref{alg:treeinit}). (i) Nearby points are grouped into \emph{pieces}. (ii) Each piece is binned into basic units by the geodesic distance from the lowest point of the piece. (iii) Each unit is a node that is connected to a nearby unit, which gives the skeleton of the piece. (iv) The pieces are connected into the tree skeleton, and a piece that cannot be connected stays a \emph{free piece} or is removed. (v) The tree skeleton is split into the centerlines of the trunk and the branches.

\myparagraph{Completion.} The completion attaches each remaining free piece to the tree skeleton by a cubic Hermite curve where it finds a plausible junction (line~\ref{line:treeinit-attach} of \cref{alg:treeinit}), and removes the free pieces that find none. The radii then follow from the measured trunk radius $r_{\mathrm{trunk}}$ and the pipe model, which gives the initial axial tree $T_q$.

\subsection{Tree Refinement}
\label{sec:supp-refine}

\myparagraph{Pose and shape parameters.}\label{sec:supp-refine-params}
The refinement adjusts the pose and shape parameters $\boldsymbol{\theta}$ of a tree. The trunk has a rigid placement: a yaw, a lean across and along the row, and a base offset on the ground. Every branch has a rotation by an azimuth and an elevation about its attachment point, a length scale, and a droop that bends it downward toward its tip. The topology and the radii stay fixed.

\myparagraph{Targets.} The \emph{wood coverage} $w_v\in[0,1]$ of a view $v$ is the fraction of a pixel that wood covers. Above the horizon, it is read from the position of the pixel color between the sky color and the wood color, and below the horizon, it is 1 on every pixel that is not sky. The target tree mask $m_v$ keeps the wood coverage on the pixels that the stereo depth places in the tree's slice of the row. The binary weight $c_v$ excludes the other pixels that may show wood, which in the canopy region belong to the neighboring trees and the rows behind, and the pixels of $\mathcal{F}$. The views of a tree are the frames near it that have a stereo pair of their own (\cref{tab:supp-settings}).

\myparagraph{Optimization.} Starting from the $\boldsymbol{\theta}$ of the initial axial tree, the loss is minimized with Adam in two stages. The first stage fits the yaw and the base offset of the trunk, from several starting points, in 25 steps, and the second stage fits all parameters jointly in 40 steps.

\subsection{Background, Materials, and Lighting}
\label{sec:supp-background}

\begin{figure*}[t]
  \centering
  \includegraphics[width=\linewidth]{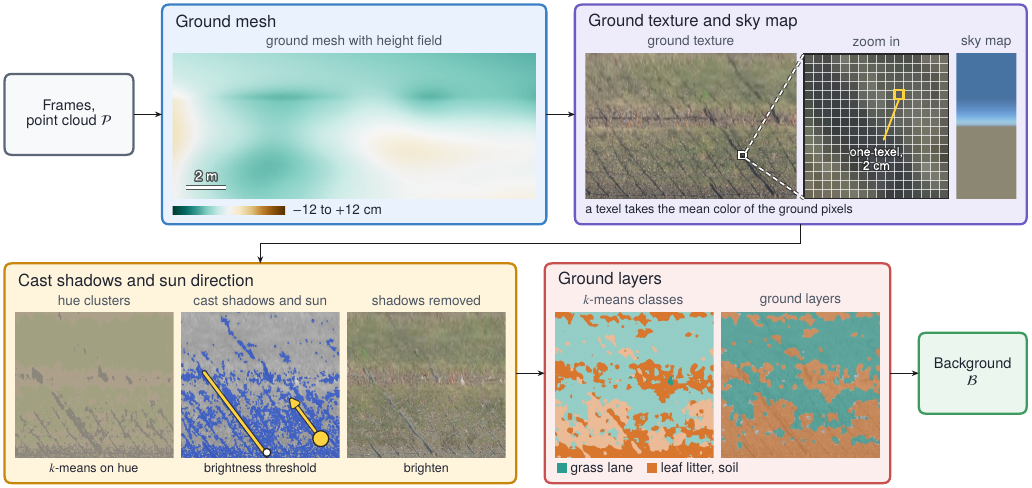}
  \caption{\textbf{Background measurement}. In the cast shadows panel, the shadow texels are blue, the arrow is the sun direction that the agent reads, and the line is the shadow that a post casts under it. In the $k$-means classes, the classes of one layer are shades of one color.}
  \label{fig:supp-background}
\end{figure*}

\myparagraph{Background agent (measure).} The background $\mathcal{B}$, the ground and the sky around the row, is built from the frames and $\mathcal{P}$ (\cref{fig:supp-background}).

\emph{Ground mesh.} The ground points of $\mathcal{P}$ are discretized into a grid of cells, each represented by its center at a low percentile of the heights of its points. A plane is fitted to these points, and the height field is the difference between the cell heights and the plane.

\emph{Ground texture and sky map.} The agent sets the pixel color thresholds that separate the sky pixels from the ground pixels. Each texel takes the mean color of the ground pixels that it covers, and the sky map takes the mean color of the sky pixels at each elevation.

\emph{Cast shadows and sun direction.} The texels are clustered by hue with $k$-means, and the shadow mask is extracted with a brightness threshold relative to the lit texels of each cluster. The agent reads the sun direction (azimuth and elevation) from the frames and verifies it by comparing the shadows that the foreground objects cast under this sun with the extracted shadow mask. The shadow texels are then brightened to the lit texels around them for the parsing of the ground layers.

\emph{Ground layers.} The texels of the shadow-free ground texture are clustered by color with $k$-means, and the agent categorizes the classes into a base ground and the covers that lie on it, such as snow over soil. Each layer later receives its own ground material.

\myparagraph{Background agent (generate).} Given a text prompt, such as a season or a weather condition, the agent retrieves sky and ground assets through the Poly Haven API~\cite{polyhaven} and composites them into the scene.

\myparagraph{Materials-and-lighting agent.} The materials-and-lighting agent works only on the measured background. The bark and ground (each layer) materials are extracted from the frames with Material Palette~\cite{lopes2024materialpalette}. The agent then renders the scene, compares it with the frames, and adjusts the lighting and the materials with the tools of \cref{tab:supp-tooldesc}.

\section{Details of L-TreeSim}
\label{sec:supp-ltreesim}

\subsection{Parametric Axial Tree}
\label{sec:supp-axial}

\Cref{tab:supp-notation} lists the symbols of a parametric axial tree that this section uses.

\begin{table}[!ht]
  \caption{\textbf{Notation of a parametric axial tree.}}
  \label{tab:supp-notation}
  \centering\footnotesize\setlength{\tabcolsep}{4pt}
\begin{tabular}{@{}l>{\raggedright\arraybackslash}p{0.68\linewidth}@{}}
\toprule
Symbol & Definition \\ \midrule
$T=(t,\mathcal{O})$ & axial tree at the phenological time $t$, with the organs $\mathcal{O}$ \\
$k$ & an organ of $\mathcal{O}$ \\
$\mathrm{tp}(k)$ & its type: trunk, branch, bud, flower, or fruit \\
$\mathrm{pa}(k)$ & its parent organ (the trunk has none) \\
$\mathrm{at}(k)\in[0,1]$ & its attachment position on the parent, as an arc-length fraction of the parent's centerline \\
$\mathcal{G}_k=(\mathbf{P}_k,\mathbf{r}_k)$ & its geometry: the centerline and the per-point radii \\
$\mathbf{P}_k(a)$ & point of the centerline at the arc-length fraction $a\in[0,1]$ \\
$r_k(s)$ & radius at the arc length $s$ \\
$L_k$ & length of the centerline \\
$t^{\mathrm{b}}_k,\ t^{\mathrm{d}}_k$ & birth and death times; the organ is active when $t^{\mathrm{b}}_k\le t<t^{\mathrm{d}}_k$ \\
$\ell$ & branch level: 0 for the trunk, 1 for a primary branch, 2 for a branch on a primary branch, and so on \\
\bottomrule
\end{tabular}
\end{table}

\subsection{Physics Model}
\label{sec:supp-physics}

\myparagraph{Links and joints.} A woody organ $k$ of length $L_k$ and branch level $\ell$ is cut into
\begin{equation}
  n^{\mathrm{link}}_k=\mathrm{clip}\big(\lceil L_k/l_{\max}(\ell)\rceil,\ n_{\min}(\ell),\ n_{\max}(\ell)\big)
  \label{eq:links}
\end{equation}
links of equal arc length, where the maximum link length $l_{\max}$ and the link counts $n_{\min}$ and $n_{\max}$ are set per level (\cref{tab:supp-settings}) within a budget of 240 links, set by the practical size limit of a PhysX articulation. Each link $j$ has the mass
\begin{equation}
  m_j=\rho\,\pi\int_0^{l_j}\max\big(r_j(s),\,r_{\mathrm{m}}\big)^{2}\,\mathrm{d}s,
  \label{eq:linkmass}
\end{equation}
where $l_j$ is the length of the link, $r_j(s)$ is the radius of the wood at a distance $s$ along the link from its base, $\rho=850$\,kg/m$^3$ is the density of the wood~\cite{munn2026orchardbench}, and $r_{\mathrm{m}}=4$\,mm is a radius floor for the mass, which keeps thin wood stable enough for simulation.

\myparagraph{Branch break and fruit fall.} Branches of fruit trees can break under the weight of their fruit~\cite{ishii2022strain}. A branch breaks and a fruit falls when its load stays above its threshold for a time $\tau=0.1$\,s, and a fruit also falls at once under three times that threshold. Wood breaks when the bending stress reaches its modulus of rupture, $\sigma_r=50$\,MPa~\cite{munn2026orchardbench}, which joint $j$ reaches at its rupture angle $\varphi^{r}_j$. With $\Delta\varphi_j$ the bending of the joint away from its rest angles and $F_f$ the force on the stem of fruit $f$,
\begin{equation}
\begin{aligned}
  \varphi^{r}_j&=\frac{\sigma_r\pi\,r_j(0)^3}{4K_j},\\
  \Delta\varphi_j&=\Big(\sum_{\hat{\mathbf{a}}}\big(\varphi_j(\hat{\mathbf{a}})-\varphi^{*}_j(\hat{\mathbf{a}})\big)^{2}\Big)^{1/2},\\
  \text{branch break:}&\quad \Delta\varphi_j\ge\varphi^{r}_j\ \ \text{for}\ \tau,\\
  \text{fruit fall:}&\quad F_f>F_{\mathrm{ret}}\ \ \text{for}\ \tau,\ \ \text{or}\ \ F_f>3F_{\mathrm{ret}},
\end{aligned}
  \label{eq:break}
\end{equation}
where $\varphi_j(\hat{\mathbf{a}})$ is the bending angle of joint $j$ about the bending axis $\hat{\mathbf{a}}$, measured from the reconstructed pose, $r_j(0)$ is the radius of the wood at the joint, the sum runs over the two bending axes, and $F_{\mathrm{ret}}=15$\,N is the retention force of a stem. A joint whose bending exceeds its rupture angle breaks, and the branch beyond it falls (\cref{fig:supp-branch-break}).

\myparagraph{Simulation.} The articulation is simulated in Isaac Sim (PhysX) at 240 steps per second. Damping acts on the links and not on the joint springs, and a joint that bears very little mass is given a minimum inertia, which keeps thin twigs stable under contact. \Cref{tab:supp-settings} lists these values and the solver iterations.

\begin{algorithm}[!ht]
\caption{$\mathrm{Phys}(T)$: articulation with sag-free initialization}
\label{alg:phys}
\small
\begin{algorithmic}[1]
\Require axial tree $T$, wood constants $E$, $\rho$
\Ensure articulation $\mathcal{J}$
\State cut each woody organ into links (\cref{eq:links})
\For{each link $j$}
  \State $m_j\gets$ \cref{eq:linkmass}, \quad $K_j\gets$ \cref{eq:halflink}
\EndFor
\For{each link $j$, from the tips to the trunk}
  \State $\bar m_j,\ \bar{\mathbf{c}}_j\gets$ mass and center of $j$ and all links beyond it
  \State $\mathbf{M}_j\gets(\bar{\mathbf{c}}_j-\mathbf{b}_j)\times\bar m_j\,\mathbf{g}$
  \State $\varphi^{*}_j(\hat{\mathbf{a}})\gets-\mathbf{M}_j\cdot\hat{\mathbf{a}}/K_j$
\EndFor
\State one rigid body per link, with a joint $(K_j,\varphi^{*}_j)$ at its base
\State fix the base of the trunk
\State hang each fruit from its link by a stem that can release
\State attach the buds and flowers to their links
\State \Return $\mathcal{J}$
\end{algorithmic}
\end{algorithm}

\myparagraph{Overall procedure.} \Cref{alg:phys} presents the logic of the operator $\mathrm{Phys}(T)$, which builds the articulation of an axial tree from the definitions above.

\subsection{Growth Model}
\label{sec:supp-growth}

The growth operator edits the axial tree with three operations: \emph{add} creates an organ and sets its $t^{\mathrm{b}}$, \emph{grow} elongates or thickens an organ with its base fixed, and \emph{remove} sets $t^{\mathrm{d}}$ on an organ and on everything it bears. \Cref{tab:supp-settings} lists the constants of this section.

\begin{figure}[t]
  \centering
  \includegraphics[width=\linewidth]{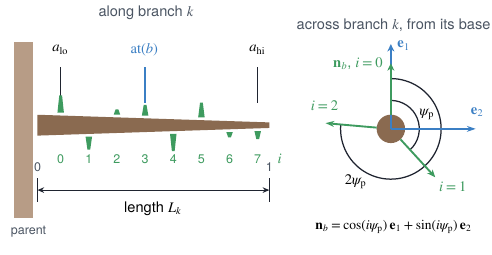}
  \caption{\textbf{Bud placement.} \emph{Left}: the lateral buds of a branch are evenly spaced between the fractions $a_{\mathrm{lo}}$ and $a_{\mathrm{hi}}$ of its length. \emph{Right}: seen along the branch, each bud is turned by the divergence angle $\psi_{\mathrm{p}}$ from the one before, starting from $\mathbf{e}_1$.}
  \label{fig:supp-budplace}
\end{figure}

\myparagraph{Bud placement.} A branch $k$ of level $\ell$ bears
\begin{equation}
  n^{\mathrm{bud}}_k=\big\lfloor (a_{\mathrm{hi}}-a_{\mathrm{lo}})\,L_k\,\nu_\ell\big\rfloor
  \label{eq:buds}
\end{equation}
lateral buds, where $L_k$ is the length of the branch and $\nu_\ell=0.3,0.2,0.1$ buds per cm is the bud density for branch levels 1, 2, and 3 and above. The buds are evenly spaced between the fractions $a_{\mathrm{lo}}=0.10$ and $a_{\mathrm{hi}}=0.95$ of the branch, in the distribution of spiral phyllotaxis~\cite{prusinkiewicz1990algorithmic}. The $i$-th bud $b$ of the branch, where $i=0,\dots,n^{\mathrm{bud}}_k-1$, is attached and directed as
\begin{equation}
\begin{gathered}
  \mathrm{at}(b)=a_{\mathrm{lo}}+(a_{\mathrm{hi}}-a_{\mathrm{lo}})\,\tfrac{i}{\max(n^{\mathrm{bud}}_k-1,\,1)},\\
  \mathbf{n}_b=\cos(i\psi_{\mathrm{p}})\,\mathbf{e}_1+\sin(i\psi_{\mathrm{p}})\,\mathbf{e}_2,
\end{gathered}
  \label{eq:budplace}
\end{equation}
where $\mathbf{n}_b$ is the direction of the bud, $\psi_{\mathrm{p}}=137.5^\circ$ is the divergence angle of the spiral, and $\mathbf{e}_1$ and $\mathbf{e}_2$ are two orthonormal vectors perpendicular to the branch at the position of the bud (\cref{fig:supp-budplace}). The reconstructed branches bear lateral buds only, and the newly grown shoot gets its lateral buds and one terminal bud at its tip (\cref{fig:supp-growth-series}, shoot). A short shoot carries only the terminal bud.

\myparagraph{Bud fates.} The fate $y_b$ of a bud $b$ is drawn from
\begin{equation}
\begin{gathered}
  \Pr(y_b=y)=\begin{cases}\pi_{\mathrm{cl}(\mathrm{pa}(b)),\,y} & \mathrm{at}(b)=1\ \text{(terminal)},\\[2pt] z_{\zeta(\mathrm{at}(b)),\,y} & \mathrm{at}(b)<1\ \text{(lateral)},\end{cases}\\
  y\in\{\mathrm{L},\mathrm{M},\mathrm{S},\mathrm{F},\varnothing\},
\end{gathered}
  \label{eq:fate}
\end{equation}
where $\mathrm{cl}(k)$ is the length class of organ $k$ (S for $L_k<5$\,cm, M for $L_k<20$\,cm, and L otherwise) and $\zeta$ is the segment of the parent in which the bud is attached: base $[0,0.3)$, middle $[0.3,0.7)$, or tip $[0.7,1)$. The probabilities $\pi$ of a terminal bud follow \citet{costes2008mapplet}, and the probabilities $z$ of a lateral bud are inspired by the branching statistics of apple shoots~\cite{renton2006similarities} (\cref{tab:fate}). A dead bud never grows again. A flower cluster also bears one bourse shoot in the same season with a probability of 0.66, which is medium (0.27) or short (0.39)~\cite{costes2008mapplet}. \Cref{fig:supp-growth-series} (buds) shows the fates of five neighboring buds.

\begin{table}[t]
  \caption{\textbf{Bud fate probabilities and branching angle.} A bud grows into a long, medium, or short shoot (L, M, S) or a flower cluster (F), or dies ($\varnothing$). $\beta$ is the branching angle of the shoot (\cref{eq:shoot}).}
  \label{tab:fate}
  \centering\footnotesize\setlength{\tabcolsep}{3.5pt}
  \resizebox{\ifdim\width>\linewidth\linewidth\else\width\fi}{!}{%
\begin{tabular}{@{}ll ccccc c@{}}
\toprule
Bud & Condition & L & M & S & F & $\varnothing$ & $\beta$ \\ \midrule
terminal & parent L ($\ge$20\,cm) & .21 & .08 & 0   & .71 & 0   & $0^\circ$ \\
         & parent M (5--20\,cm) & .02 & .04 & .02 & .85 & .07 & $0^\circ$ \\
         & parent S ($<$5\,cm) & 0   & .02 & .15 & .58 & .25 & $0^\circ$ \\ \midrule
lateral  & base $\mathrm{at}(b)<0.3$          & 0   & 0   & 0   & 0   & 1   & -- \\
         & middle $0.3\le \mathrm{at}(b)<0.7$ & 0   & .05 & .35 & .15 & .45 & $45^\circ$ \\
         & tip $\mathrm{at}(b)\ge0.7$         & .05 & .15 & .30 & .30 & .20 & $45^\circ$ \\ \bottomrule
\end{tabular}}
\end{table}

\myparagraph{Shoot length.} A shoot $c$ grows from its bud $b$ as a straight branch,
\begin{equation}
\begin{aligned}
  \mathbf{d}&=\cos\beta\,\hat{\mathbf{e}}+\sin\beta\,\mathbf{n}_b,\\
  \mathbf{P}_c(a)&=\mathbf{P}_{\mathrm{pa}(b)}\big(\mathrm{at}(b)\big)+a\,L_c(t)\,\mathbf{d},\\
  L_c(t)&=f(t)\,\bar L_c,
\end{aligned}
  \label{eq:shoot}
\end{equation}
where $\hat{\mathbf{e}}$ is the unit tangent of the parent of the bud at its attachment point, $\mathbf{n}_b$ is the direction of the bud, and $\beta$ is the branching angle~\cite{costes2008mapplet}. A shoot of class $y$ has the final length $\bar L_c=\bar L_y(1+0.3\,\xi)$, with $\xi\sim\mathcal{U}(-1,1)$ drawn once per shoot, and reaches the fraction $f(t)=0.1,0.4,1$ of it at $t=1,2,3$, so its current length is $L_c(t)=f(t)\,\bar L_c$.

\myparagraph{Wood radius.} The reconstructed wood starts from the radii of \cref{eq:thickness-concise}, and a shoot of the season tapers from its base to its tip~\cite{costes2008mapplet},
\begin{equation}
\begin{aligned}
  r_c(s)&=r_{\mathrm{apex}}+\Big(1-\frac{s}{L_c(t)}\Big)\big(r_c^{\mathrm{base}}-r_{\mathrm{apex}}\big),\\
  r_c^{\mathrm{base}}&=r_{\mathrm{apex}}+(r_{\max}-r_{\mathrm{apex}})\min\!\Big(1,\frac{\bar L_c}{\bar L_{\mathrm{L}}}\Big)f(t),
\end{aligned}
  \label{eq:taper}
\end{equation}
where $r_{\mathrm{apex}}$ is the radius at the tip, $r_{\max}$ is the largest base radius, and $\bar L_{\mathrm{L}}$ is the final length of the long class. At harvest, every woody organ thickens by the pipe model~\cite{shinozaki1964pipe},
\begin{equation}
\begin{aligned}
  \hat r_k(s)^{\gamma}&=r_{k,\mathrm{tip}}^{\,\gamma}+\sum_{c} r_c(0)^{\gamma},\\
  r_k(s)&\leftarrow\max\big(\hat r_k(s),\,r_k(s)\big),
\end{aligned}
  \label{eq:thicken}
\end{equation}
where $\gamma=2.49$ is the pipe-model exponent~\cite{costes2008mapplet}, $r_{k,\mathrm{tip}}$ is the tip radius of organ $k$, and $c$ runs over its woody children attached at or beyond $s$, including the shoots of the season, so that no radius shrinks.

\myparagraph{Fruit radius.} A fruit is a sphere whose mass $W$ follows the expolinear model~\cite{lakso1995expolinear} from petal fall on,
\begin{equation}
\begin{aligned}
  W(t)&=\frac{C_m}{R_m}\ln\!\big(1+e^{R_m(d(t)-d_{\mathrm{lag}})}\big),\\
  R_f(t)&=\Big(\frac{3W(t)}{4\pi\rho_f}\Big)^{1/3},
\end{aligned}
  \label{eq:fruit}
\end{equation}
where $d(t)$ is the number of days after bloom at time $t$, $C_m$ and $R_m$ are the maximum absolute and relative growth rates, $d_{\mathrm{lag}}$ is the lost time~\cite{costes2008mapplet}, and $\rho_f=0.82$\,g/cm$^3$ is the density of the fruit ($W$ in g, $R_f$ in cm). $d(t)$ interpolates the days of the key stages, which are set according to the phenological calendar (\cref{tab:supp-settings}), with a monotone cubic~\cite{fritsch1980monotone}. \Cref{fig:supp-growth-series} (fruit) shows one fruit from petal fall to harvest.

\myparagraph{Fruit set and the end of the season.} At petal fall, 10 days after bloom ($t=2$), the lateral flowers of a cluster drop and its king flower sets a fruit with a probability of 0.3, which corresponds to the usual thinning practice~\cite{costes2008mapplet}. Until the next dormant stage, the pedicels fall with the leaves, and a short shoot that bore a flower cluster dies with a probability of 0.3~\cite{costes2008mapplet}.

\myparagraph{Interpolation between key stages.} The rules above give the axial tree at the key stages (integer times), each called a \emph{key tree}. At a time $t=t_0+\mu$ between two key stages, with $t_0$ an integer and $\mu\in[0,1]$, the tree is interpolated from the key trees at $t_0$ and $t_0+1$ (\cref{fig:supp-growth-series}), following the growth functions of plant animation~\cite{prusinkiewicz1993animation}, which depend on the age of an organ. Its organs are the organs of the later key tree that are active at $t$. Each organ $k$ progresses through its own window $[\mu_0,\mu_1]$ of the interval (\cref{tab:supp-windows}):
\begin{equation}
\begin{aligned}
  u_k&=S\!\Big(\frac{\mu-\mu_0-\kappa_k(\mu_1-\mu_0)}{(1-\kappa_k)(\mu_1-\mu_0)}\Big),\\
  L_k(t)&=L^{(0)}_k+u_k\big(L^{(1)}_k-L^{(0)}_k\big),\\
  r_k(s,t)&=r^{(0)}_k(s)+u_k\big(r^{(1)}_k(s)-r^{(0)}_k(s)\big),
\end{aligned}
  \label{eq:interp}
\end{equation}
where the superscripts $(0)$ and $(1)$ denote the two key trees, $S(x)=3x^2-2x^3$ on $[0,1]$ (clipped outside) is the smoothstep function, and $\kappa_k$ delays the start of an organ: it is 0 for an organ at the tip of its parent, $\mathrm{at}(k)=1$, and a fixed value in $[0,\tfrac14)$ computed from the identifier of the organ otherwise, which staggers the lateral buds. A bud and a flower also have a short centerline with a radius. For a flower this serves as the pedicel, and the petals are attached at its tip.

\begin{table}[t]
  \caption{\textbf{Growth windows between key stages.} In \cref{eq:interp}, an organ grows during the part $[\mu_0,\mu_1]$ of the interval between two key stages, which depends on its type. A fruit is on the tree from petal fall through harvest ($t=3$) and is removed after it.}
  \label{tab:supp-windows}
  \centering\footnotesize\setlength{\tabcolsep}{3.5pt}
  \resizebox{\ifdim\width>\linewidth\linewidth\else\width\fi}{!}{%
\begin{tabular}{@{}l ccccc@{}}
\toprule
Interval & Trunk & Branch & Bud & Flower & Fruit \\ \midrule
dormant to bud break ($t_0=0$) & $[0,1]$   & $[0,0.9]$  & $[0,1]$      & $[0.3,0.9]$ & -- \\
bud break to bloom ($t_0=1$)   & $[0,1]$   & $[0,1]$    & $[0,1]$      & $[0,0.5]$   & -- \\
bloom to harvest ($t_0=2$)     & $[0.5,1]$ & $[0,0.45]$ & $[0.45,0.6]$ & $[0,0.1]$   & \cref{eq:fruit} \\
harvest to dormant ($t_0=3$)   & $[0,1]$   & $[0,1]$    & $[0,1]$      & $[0,1]$     & -- \\ \bottomrule
\end{tabular}}
\end{table}

\myparagraph{Overall procedure.} \Cref{alg:grow} presents the logic of the operator $\mathrm{Grow}(T,t)$, which applies the rules above from one key stage to the next.

\begin{algorithm}[!ht]
\caption{$\mathrm{Grow}(T,t)$}
\label{alg:grow}
\small
\begin{algorithmic}[1]
\Require dormant axial tree $T_0$, time $t\ge0$, random seed
\Ensure axial tree at time $t$
\State the branches of $T_0$ get their lateral buds (\cref{eq:buds,eq:budplace})
\For{$n=1,\dots,\lceil t\rceil$} \Comment{key tree $T_n$ from $T_{n-1}$}
  \If{$n\bmod 4=1$} \Comment{bud break}
    \State each new bud draws its fate (\cref{eq:fate})
    \State a shoot (\cref{eq:shoot}) or a flower cluster grows from it
  \ElsIf{$n\bmod 4=2$} \Comment{bloom}
    \State the shoots elongate
  \ElsIf{$n\bmod 4=3$} \Comment{harvest}
    \State each king flower sets a fruit with probability 0.3
    \State the fruits grow by the expolinear model
    \State the shoots get their final length and buds (\cref{eq:buds})
    \State the woody organs thicken by the pipe model
  \Else \Comment{after harvest, to the next dormant stage}
    \State the fruits, picked at harvest, are removed
    \State a short shoot that bore a cluster dies with probability 0.3
  \EndIf
\EndFor
\State \textbf{if} $t$ is an integer \textbf{then return} $T_t$
\State \Return the tree derived from $T_{\lfloor t\rfloor}$ and $T_{\lceil t\rceil}$ (\cref{eq:interp})
\end{algorithmic}
\end{algorithm}

\myparagraph{Leaves and petals.} Leaves and petals are drawn for rendering on the active buds and flowers and move with the link that bears them. A bud bears two or three leaves, and a short shoot with a fruit bears three to five. A flower cluster has one king flower and three to five lateral flowers. Each flower bears its petals, a mesh asset at the tip of its pedicel, which is smaller before bloom and removed at petal fall. \Cref{tab:supp-settings} lists the leaf sizes.

\section{Experimental Details}
\label{sec:supp-setup}
\subsection{Datasets}
\label{sec:supp-data}
\Cref{tab:supp-data} lists the rows of each dataset with their numbers of frames, trees, and posts.

\begin{table}
  \caption{\textbf{Details of the three datasets.} The trees and posts of the field rows are counted based on video frames, and those of o-sim are ground truth.}
  \label{tab:supp-data}
  \centering\footnotesize
\begin{tabular}{@{}llccc@{}}
\toprule
Dataset & Row & Frames & Trees & Posts \\ \midrule
o-sunny & 1 & 425 & 33 & 4 \\
        & 2 & 497 & 34 & 5 \\
        & 3 & 496 & 33 & 4 \\ \midrule
o-snow  & 1 & 540 & 34 & 4 \\
        & 2 & 540 & 31 & 3 \\
        & 3 & 540 & 33 & 4 \\ \midrule
o-sim   & 1 & 500 & 30 & 4 \\ \bottomrule
\end{tabular}
\end{table}

\begin{table}[tp]
  \caption{\textbf{Key implementation defaults.} The symbols are defined in \cref{eq:pair} (stereo pairs), \cref{alg:agent} (agents), \cref{eq:links} (links), and \cref{sec:supp-growth} (growth model).}
  \label{tab:supp-settings}
  \centering\footnotesize\setlength{\tabcolsep}{3pt}
\begin{tabular}{@{}p{0.60\linewidth}p{0.36\linewidth}@{}}
\toprule
Setting & Default \\ \midrule
\multicolumn{2}{@{}l}{\emph{3D reconstruction}} \\
Frames registered by SfM & every second, $600\times960$ \\
Stereo matching & $1200\times1920$, 32 iterations \\
Target baseline-to-depth ratio $\lambda^{\star}$ of a stereo pair & 0.09 \\
Frame window $n_{\mathrm{f}}$ for the partner frame & 14 registered frames \\
Limit $\theta_{\max}$ of the angle between the two orientations & $12^\circ$ \\ \midrule
\multicolumn{2}{@{}l}{\emph{Agents}} \\
Attempts $A$ of an agent (generator, then verifier) & at most 2 \\
Tool rounds $R$ of an attempt & at most 18 \\ \midrule
\multicolumn{2}{@{}l}{\emph{Tree refinement}} \\
Views of a tree: number; distance along the row & at most 6; within 1.6\,m \\
Learning rate of Adam & 0.02 \\ \midrule
\multicolumn{2}{@{}l}{\emph{Background, materials, and lighting}} \\
Height field: cell; height & 0.5\,m; 10th percentile below 0.3\,m \\
Resolution of the ground mesh & 0.1\,m \\
Texel of the ground texture & 2\,cm \\
Shadowed texel: darker than the lit ground by; window & factor 0.7; 1\,m \\
Color classes of the ground texture & 3 ($k$-means) \\ \midrule
\multicolumn{2}{@{}l}{\emph{Physics model}} \\
Links of the trunk: $l_{\max}$; $n_{\min}$--$n_{\max}$ & 0.30\,m; 8--12 \\
Links of a branch of level 1 & 0.15\,m; 3--8 \\
Links of a branch of level 2 & 0.20\,m; 2--5 \\
Links of a branch of level 3 and above & 0.25\,m; 1--3 \\
Damping of a link: linear; angular & 1\,s$^{-1}$; 5\,s$^{-1}$ \\
Solver iterations: position; velocity & 32; 4 \\
Minimum joint-space inertia of a joint & $3\times10^{-4}$\,kg\,m$^2$ \\
Spring of a fruit stem & 0.02\,N\,m/rad \\ \midrule
\multicolumn{2}{@{}l}{\emph{Growth model}} \\
Days of the key stages $t=0,\dots,4$ & 0; 21; 46; 180; 365 \\
Final shoot length $\bar L_{\mathrm{L}}$; $\bar L_{\mathrm{M}}$; $\bar L_{\mathrm{S}}$ & 40; 15; 3\,cm \\
Elongated fraction $f$ at $t=1$; 2; 3 & 0.1; 0.4; 1 \\
Shoot radii $r_{\mathrm{apex}}$; $r_{\max}$ & 0.75\,mm; 6\,mm \\
Fruit growth $C_m$; $R_m$; $d_{\mathrm{lag}}$ & 1.8\,g/day; 0.167\,day$^{-1}$; 28\,days \\
Fruit density $\rho_f$ & 0.82\,g/cm$^3$ \\
Leaf blade on a branch of level 1; 2; 3 and above & 9; 7.5; 6\,cm \\
Leaf size at bud break; at bloom & 30\,\%; 60\,\% of full \\
\bottomrule
\end{tabular}
\end{table}

\subsection{Baseline Execution Details}
\label{sec:supp-baselines}

\myparagraph{Vid2Sim.} We use Vid2Sim's~\cite{xie2025vid2sim} pipeline with GLOMAP poses and monocular depth priors, followed by 3DGS training for 30{,}000 iterations with its depth and normal losses and TSDF mesh export. The voxel size and the depth range of the mesh export are set per row.

\begin{table}[t]
  \caption{\textbf{Counted trees and posts per row} (trees\,/\,posts), counted by hand on renders of the geometry of each method (\cref{sec:supp-metrics}), next to the annotation.}
  \label{tab:supp-counts}
  \centering\footnotesize\setlength{\tabcolsep}{3.5pt}
\begin{tabular}{@{}ll c cccc@{}}
\toprule
Dataset & Row & Annot. & Vid2Sim & Re$^3$Sim & SimRecon & ARGO \\ \midrule
o-sunny & 1 & 33\,/\,4 & \textbf{33}\,/\,4 & 32\,/\,4 & 31\,/\,4 & 32\,/\,4 \\
        & 2 & 34\,/\,5 & 32\,/\,\textbf{5} & 32\,/\,\textbf{5} & \textbf{33}\,/\,4 & 30\,/\,\textbf{5} \\
        & 3 & 33\,/\,4 & \textbf{33}\,/\,4 & \textbf{33}\,/\,4 & 31\,/\,4 & 32\,/\,4 \\ \midrule
o-snow  & 1 & 34\,/\,4 & 30\,/\,3 & 36\,/\,\textbf{4} & \textbf{33}\,/\,\textbf{4} & 31\,/\,\textbf{4} \\
        & 2 & 31\,/\,3 & \textbf{31}\,/\,3 & 29\,/\,3 & 30\,/\,3 & 30\,/\,3 \\
        & 3 & 33\,/\,4 & 33\,/\,4 & 33\,/\,4 & 33\,/\,4 & 33\,/\,4 \\ \midrule
o-sim   & 1 & 30\,/\,4 & 30\,/\,\textbf{4} & 30\,/\,\textbf{4} & 30\,/\,3 & 30\,/\,3 \\ \bottomrule
\end{tabular}
\end{table}

\myparagraph{Re$^3$Sim.} We use Re$^3$Sim's~\cite{han2026re3sim} pipeline with COLMAP poses, followed by 3DGS training for 30{,}000 iterations at the full resolution and OpenMVS collision-mesh reconstruction.

\myparagraph{SimRecon.} We use SimRecon's~\cite{xia2026simrecon} pipeline with COLMAP poses and CropFormer masks, followed by 2DGS training for 30{,}000 iterations, semantic Gaussians, and scene-graph construction. We evaluate its geometry as a TSDF mesh of its Gaussians, with the voxel size and the depth range set as for Vid2Sim, because its entity masks merge the trees of a frame into one mask, so no tree asset can be generated.

\begin{table*}[t]
  \caption{\textbf{Full-frame rendering metrics per row.} Every frame of a row is compared with its render at $1200\times1920$ (\cref{sec:supp-metrics}); \cref{tab:scene} reports the means over the frames of each dataset.}
  \label{tab:supp-rows}
  \centering\footnotesize\setlength{\tabcolsep}{3.5pt}
\begin{tabular}{@{}ll ccc ccc ccc ccc@{}}
\toprule
 & & \multicolumn{3}{c}{Vid2Sim} & \multicolumn{3}{c}{Re$^3$Sim} & \multicolumn{3}{c}{SimRecon} & \multicolumn{3}{c}{ARGO (ours)} \\
\cmidrule(lr){3-5}\cmidrule(lr){6-8}\cmidrule(lr){9-11}\cmidrule(lr){12-14}
Dataset & Row & PSNR $\uparrow$ & SSIM $\uparrow$ & LPIPS $\downarrow$ & PSNR $\uparrow$ & SSIM $\uparrow$ & LPIPS $\downarrow$ & PSNR $\uparrow$ & SSIM $\uparrow$ & LPIPS $\downarrow$ & PSNR $\uparrow$ & SSIM $\uparrow$ & LPIPS $\downarrow$ \\
\midrule
o-sunny & 1 & 32.07 & 0.919 & 0.113 & \textbf{32.86} & \textbf{0.939} & \textbf{0.090} & 30.19 & 0.902 & 0.155 & 17.66 & 0.429 & 0.494 \\
        & 2 & \textbf{30.67} & 0.906 & \textbf{0.115} & 30.66 & \textbf{0.912} & 0.134 & 28.39 & 0.875 & 0.201 & 16.89 & 0.398 & 0.538 \\
        & 3 & 30.44 & 0.899 & 0.112 & \textbf{31.36} & \textbf{0.933} & \textbf{0.100} & 28.38 & 0.885 & 0.189 & 17.49 & 0.435 & 0.513 \\ \midrule
o-snow  & 1 & 33.73 & 0.942 & 0.103 & \textbf{34.94} & \textbf{0.957} & \textbf{0.094} & 31.47 & 0.927 & 0.160 & 21.30 & 0.697 & 0.389 \\
        & 2 & 32.19 & 0.936 & \textbf{0.102} & \textbf{32.42} & \textbf{0.944} & 0.103 & 29.11 & 0.898 & 0.190 & 19.21 & 0.608 & 0.397 \\
        & 3 & 31.58 & 0.929 & 0.121 & \textbf{33.97} & \textbf{0.956} & \textbf{0.098} & 30.48 & 0.926 & 0.164 & 18.86 & 0.647 & 0.423 \\ \midrule
o-sim   & 1 & 26.76 & 0.860 & 0.172 & \textbf{27.50} & \textbf{0.907} & \textbf{0.110} & 26.02 & 0.868 & 0.154 & 16.17 & 0.472 & 0.414 \\
\bottomrule
\end{tabular}
\end{table*}

\begin{table*}[t]
\begin{minipage}[b]{0.485\textwidth}
  \caption{\textbf{Per-tree geometry on o-sim: mean $\pm$ standard deviation} over the 30 trees, for the metrics of \cref{tab:refine}.}
  \label{tab:supp-spread}
\end{minipage}\hfill
\begin{minipage}[b]{0.485\textwidth}
  \caption{\textbf{Usage of the agents per row.} Sum over the generator and the verifier for each agent. Each value is the mean over the seven rows, with the range in parentheses.}
  \label{tab:supp-agentstats}
\end{minipage}\par
\begin{minipage}[t]{0.485\textwidth}
  \centering\footnotesize\setlength{\tabcolsep}{2.5pt}
  \resizebox{\ifdim\width>\linewidth\linewidth\else\width\fi}{!}{%
\begin{tabular}{@{}l cccc@{}}
\toprule
Method & CD (cm) $\downarrow$ & F1@1 $\uparrow$ & F1@5 $\uparrow$ & NC $\uparrow$ \\ \midrule
Vid2Sim & $9.84\pm3.38$ & $0.078\pm0.065$ & $0.434\pm0.173$ & $0.517\pm0.019$ \\
Re$^3$Sim & $7.45\pm1.89$ & $0.112\pm0.057$ & $0.583\pm0.110$ & $0.533\pm0.013$ \\
SimRecon & $12.21\pm5.44$ & $0.069\pm0.049$ & $0.435\pm0.159$ & $0.523\pm0.020$ \\
ARGO (ours) & $\mathbf{2.42}\pm0.70$ & $\mathbf{0.268}\pm0.114$ & $\mathbf{0.926}\pm0.066$ & $\mathbf{0.575}\pm0.017$ \\ \bottomrule
\end{tabular}}
\end{minipage}\hfill
\begin{minipage}[t]{0.485\textwidth}
  \centering\footnotesize\setlength{\tabcolsep}{3pt}
  \resizebox{\ifdim\width>\linewidth\linewidth\else\width\fi}{!}{%
\begin{tabular}{@{}l ccc@{}}
\toprule
 & Foreground & Background & Mat.\ and lighting \\ \midrule
Tool calls & 31.6 (17--50) & 13.3 (9--19) & 34.1 (19--46) \\
VLM calls & 16.9 (11--33) & 10.9 (7--16) & 16.3 (9--22) \\
Input tokens ($10^3$) & 285 (187--558) & 109 (75--173) & 248 (131--329) \\
Output tokens ($10^3$) & 9.7 (4.4--15.3) & 5.5 (3.0--8.3) & 10.1 (5.8--12.5) \\
Time (min) & 5.6 (3.8--7.6) & 4.1 (3.2--5.8) & 7.2 (4.2--10.0) \\ \bottomrule
\end{tabular}}
\end{minipage}
\end{table*}

\subsection{Metrics}
\label{sec:supp-metrics}
Each method renders every frame from its own estimated camera of that frame with its own renderer, and a video frame that it did not pose takes the pose interpolated between its nearest posed frames. On o-sim, to compare with the ground truth, the geometry of each method is aligned to it by a similarity transform fitted between its estimated cameras and the ground-truth cameras of the same frames. The geometry and image metrics are computed following the implementation of FIRE3D~\cite{xia2026fire3d}, the OSPA distance by Stone Soup~\cite{thomas2017stonesoup}, and LPIPS by the \texttt{lpips} package~\cite{zhang2018lpips}.

\myparagraph{Layout metrics.} On every dataset, an annotator counts the trees and posts on orthographic renders of each method's geometry and marks each at the ground. On o-sim, these marks give the predicted positions after this alignment, and the reference positions are the ground-truth tree bases and post feet. OSPA is of order one on 2D positions, with the trees and posts of a row as one set.

\myparagraph{Scene metrics.} \emph{Geometry} (o-sim). The reference is the foreground of the row in the ground-truth scene. The ground is excluded from the reference and from every method by keeping only what lies more than 5\,cm above the ground plane. Each method is scored on its mesh within the same region, from 200{,}000 points sampled on each surface.
\emph{Rendering.} Every frame is compared with its render at $1200\times1920$ as a full frame in raw RGB, with PSNR at a data range of 1, SSIM with a $7\times7$ uniform window, and LPIPS with AlexNet, averaged over the frames of a dataset.

\myparagraph{Per-tree metrics.} \emph{Geometry.} The scene metrics are computed per tree against its ground-truth mesh, from 100{,}000 points sampled on each mesh. The trees of ARGO are matched to the ground-truth trees by base position within 0.5\,m, and each baseline enters through a cylinder crop of its mesh (radius 0.61\,m) around each ground-truth base.
\emph{Rendering.} PSNR$^*$ and SSIM$^*$ are computed over the pixels of the ground-truth tree masks, and LPIPS$^*$ on a crop per tree with the pixels outside its mask set to white, following SceneRig~\cite{luo2026scenerig}. Each metric is averaged over all frames of the o-sim dataset.

\subsection{Implementation Details}
\label{sec:supp-impl}
\Cref{tab:supp-settings} lists the key implementation defaults of ARGO. They are the same for every row of every dataset. All experiments run on one server with two AMD EPYC 7662 processors (128 cores) and eight NVIDIA RTX A6000 GPUs.

\section{Additional Results}
\label{sec:supp-results}
\begin{figure*}[t]
  \centering
  \includegraphics[width=\linewidth]{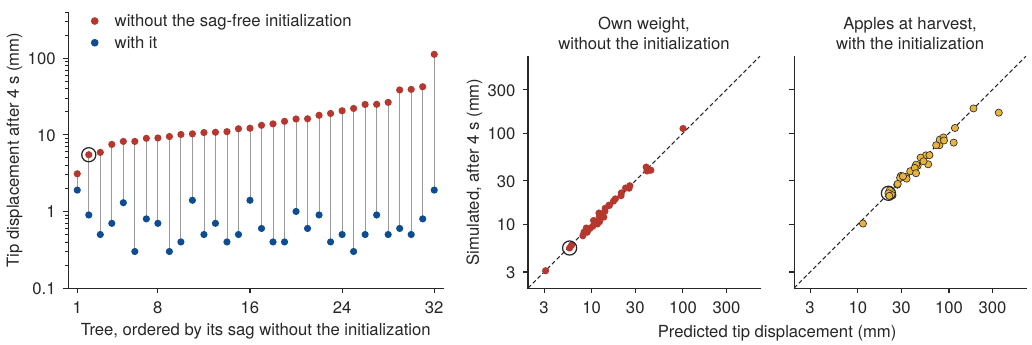}
  \caption{\textbf{Sag-free initialization and fruit load on the 32 reconstructed trees of o-sunny row~3.} \emph{Left}: the largest displacement of a branch tip of each dormant tree from its reconstructed pose after 4\,s under gravity. \emph{Middle}: the simulated displacement after 4\,s against the prediction of the linearized statics, for the dormant trees under their own weight without the initialization. \emph{Right}: the same for the trees at harvest under their apples, with the initialization. The circles mark the tree of \cref{fig:physics}.}
  \label{fig:supp-physics}
\end{figure*}

\begin{figure}[t]
  \centering
  \includegraphics[width=\linewidth]{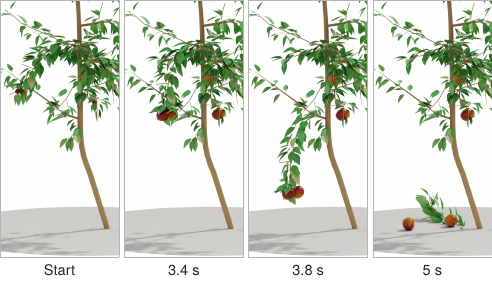}
  \caption{\textbf{Branch break under growing apples.} \emph{From left to right}: the reconstructed pose, the bent branch, the branch falling after its joint has broken, and the branch on the ground with its two apples detached.}
  \label{fig:supp-branch-break}
  \par\vspace{\floatsep}
  \captionof{table}{\textbf{Wall time per stage for one row}, in minutes on one GPU, over the seven rows.}
  \label{tab:supp-runtime}
  \centering\footnotesize
\begin{tabular}{@{}lcc@{}}
\toprule
Stage & Mean & Range \\ \midrule
SfM & 9.9 & 7.1--12.5 \\
Stereo pairing and matching & 17.9 & 15.8--19.9 \\
Point cloud fusion & 2.3 & 1.9--2.8 \\
Foreground agent and initial trees & 7.6 & 5.0--10.6 \\
Tree refinement & 6.8 & 4.5--10.6 \\
Background agent & 4.2 & 3.3--5.9 \\
Material extraction & 5.2 & 4.8--5.4 \\
Materials-and-lighting agent & 7.2 & 4.2--10.0 \\ \midrule
Total & 61.3 & 54.4--66.0 \\ \bottomrule
\end{tabular}
\end{figure}

\begin{figure*}[t]
  \centering
  \includegraphics{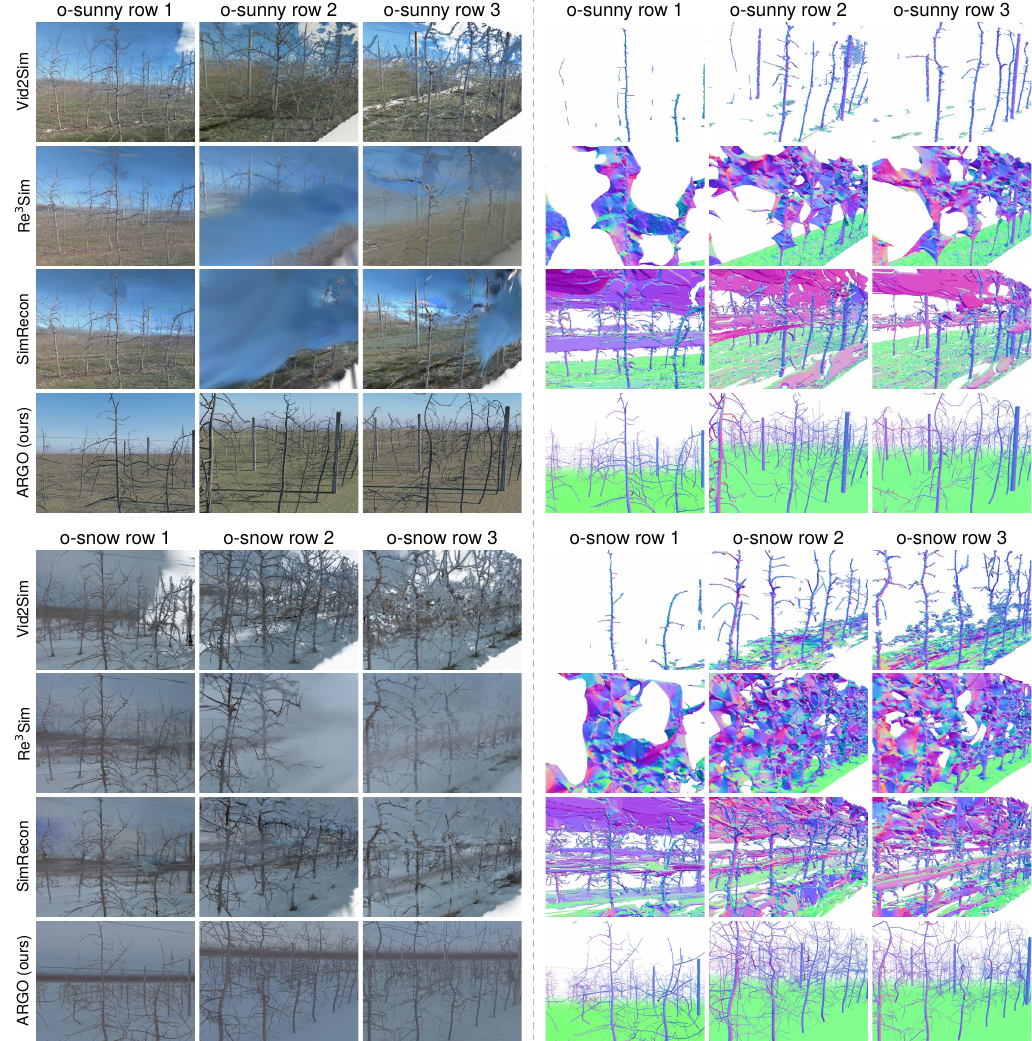}
  \caption{\textbf{Scene and surface normal renderings on o-sunny rows 1 to 3 (top) and on o-snow rows 1 to 3 (bottom).}}
  \label{fig:supp-views}
\end{figure*}

\begin{figure*}[p]
  \centering
  \includegraphics[width=\linewidth]{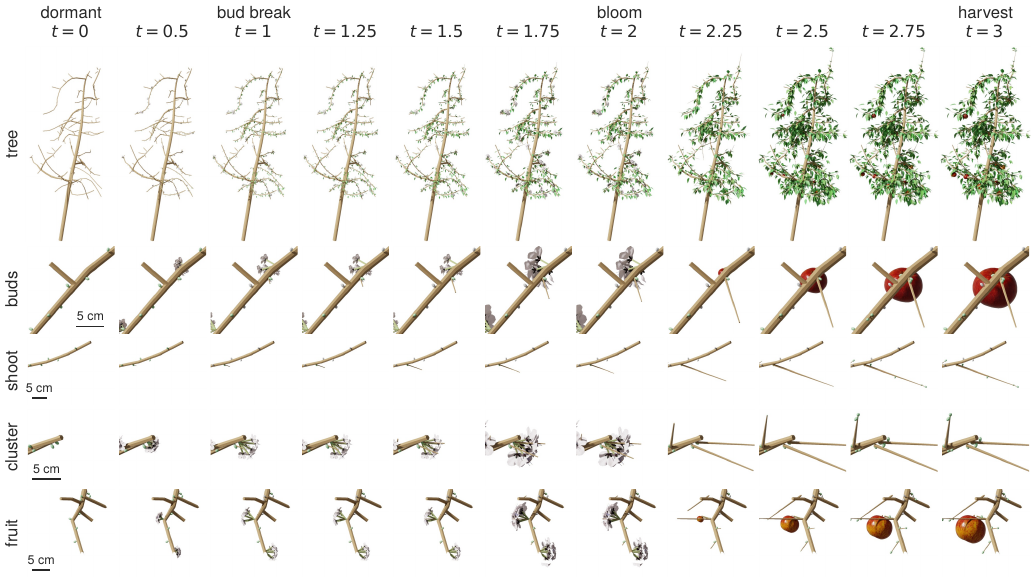}
  \caption{\textbf{Growth of one tree.} One tree at eleven times $t$ from dormancy to harvest and close-ups of its organs. In the close-ups, a bud is marked in green, and in gray when its fate is to die.}
  \label{fig:supp-growth-series}
  \par\nointerlineskip\vspace{\dblfloatsep}
  \includegraphics[width=\linewidth]{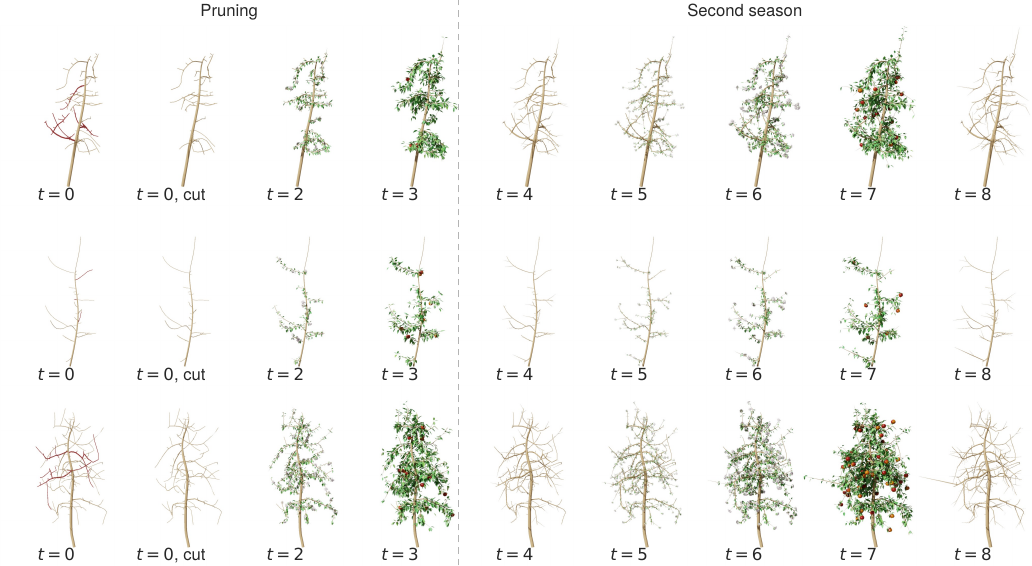}
  \caption{\textbf{Pruning and second season} of three trees. \emph{Left}: the three thickest primary branches of the dormant tree (red) are cut, and the pruned tree is grown to bloom ($t=2$) and harvest ($t=3$). \emph{Right}: the key stages of a second season of the uncut tree, from the dormant tree after the first harvest ($t=4$) through bud break, bloom, and harvest to the next dormant stage ($t=8$).}
  \label{fig:supp-growth-second}
\end{figure*}

\subsection{Scene and Tree Reconstruction}
\label{sec:supp-results-recon}

\myparagraph{Results per row.} \Cref{tab:supp-counts,tab:supp-rows} give the per-row counts for \cref{tab:layout} and the per-row rendering metrics for \cref{tab:scene}. 

\myparagraph{Variation across trees.} \Cref{tab:supp-spread} gives the standard deviation over the 30 trees of o-sim on the geometry metrics of \cref{tab:refine}. The Chamfer distance of ARGO lies between 1.39 and 3.86\,cm, and the best tree of any baseline is at 4.35\,cm, so the tree that ARGO recovers worst is closer to its ground truth than the tree that any baseline recovers best.

\myparagraph{Qualitative results.} \Cref{fig:supp-views} extends \cref{fig:views} to the other four field rows and shows the two rows of \cref{fig:views} from a closer viewpoint near the camera path. On rows 2 and 3, seen from a viewpoint off the camera path, the renders of the baselines show floating and blurred regions. On all rows, the baselines cannot recover the complex geometry of the orchard, while the scene of ARGO keeps a clear geometry.

\subsection{Agent Analysis}
\label{sec:supp-results-ablation}

\Cref{tab:supp-agentstats} summarizes the usage of the three agents on seven rows from three datasets. The background agent is the cheapest, with few tool calls to set the parameters for parsing the ground and the sky. The foreground agent makes the most VLM calls and reads the most input tokens, because it inspects the foreground candidates. The materials-and-lighting agent takes the longest, because it must render the scene after each change to compare it against the input frames.

\subsection{Physics}
\label{sec:supp-results-physics}

\myparagraph{Sag-free initialization.} \Cref{fig:supp-physics} (left) extends the result of \cref{fig:physics} from one tree to the 32 dormant trees of o-sunny row~3. Each tree is simulated under gravity, with and without the rest angles of \cref{eq:gravcomp}, and we measure the largest displacement of a branch tip from the reconstructed pose. After 4\,s, a tree without the initialization has sagged by 12.8\,mm in the median and by up to 112.3\,mm, while a tree with it has moved by 0.6\,mm in the median and by at most 1.9\,mm. The sag without the initialization can also be predicted without a simulation by the linearized statics. Each joint turns by $\mathbf{M}_j\cdot\hat{\mathbf{a}}/K_j$ about its bending axes, with the moment $\mathbf{M}_j$ of \cref{eq:gravcomp} taken in the reconstructed pose. The simulated sag differs from this prediction by 5.4\,\% on average and by at most 12.6\,\% (\cref{fig:supp-physics}, middle).

\myparagraph{Fruit load.} \Cref{fig:supp-physics} (right) extends the fruit load of \cref{fig:physics} to the 32 trees at harvest, which bear 6 to 26 apples of 191\,g each. The rest angles balance the weight of the wood only, so the apples lower the branches from the reconstructed pose: after 4\,s, the largest tip displacement of a tree is 43.9\,mm in the median and at most 186.6\,mm. For 31 of the trees, it differs from the prediction of the linearized statics by 6.9\,\% on average and by at most 30\,\%. The remaining tree is the tree of \cref{fig:supp-branch-break}: its thin branch with two apples hangs steeper as it bends, which shortens the lever arm of the apples, and the linearization leaves this out.

\myparagraph{Branch break under heavy load.} \Cref{fig:supp-branch-break} shows the break rule on one tree in a simulation with accelerated apple growth. Over the first 4\,s, the diameter of each apple rises from 40\,\% to 106\,\% of its diameter at harvest, and its weight follows its volume from 12\,g to 229\,g. The most loaded joint breaks 3.47\,s into the simulation, when an apple weighs 209\,g, and the branch beyond it falls to the ground.

\subsection{Growth}
\label{sec:supp-results-growth}

All trees of this section are the 32 refined trees of o-sunny row~3, grown with one random seed. Tree 14 is the tree of \cref{fig:physics,fig:growth}.

\myparagraph{Key stages and interpolations.} \Cref{fig:supp-growth-series} shows tree 14 at eleven times from dormancy to harvest: the four trees at the key stages are generated by the growth rules, and the seven trees between them are derived by \cref{eq:interp}.

\myparagraph{Pruning.} \Cref{fig:supp-growth-second} (left) applies the \emph{remove} operation of \cref{sec:supp-growth} to three dormant trees. The three thickest primary branches of each tree are cut, which removes 13 to 29\,\% of its wood. A pruned tree remains a valid axial tree, so $\mathrm{Grow}$ takes it to harvest and $\mathrm{Phys}$ builds it into an \mbox{articulation}.

\myparagraph{Second season.} \Cref{fig:supp-growth-second} (right) extends \cref{fig:growth} by a second season on the same three trees, from $t=4$ to $t=8$. The shoots of the first season now bear buds of their own, so every tree flowers on more sites.

\subsection{Runtime}
\label{sec:supp-results-runtime}

\myparagraph{Scene construction.} A row takes about one hour from its frames to its scene on the server of \cref{sec:supp-impl} (\cref{tab:supp-runtime}). Stereo matching is the longest stage, and the three agent stages together take about a third of the time. Rendering one frame at $1200\times1920$ for the evaluation takes 4 to 5\,s.

\myparagraph{Physics simulation.} The articulations are simulated on the CPU at 240\,Hz. One step takes 27\,ms for a dormant tree of 224 links, 31\,ms for the same tree at harvest (240 links, 15 apples), and 0.7 to 0.9\,s for the row of 32 trees.

\myparagraph{Growth.} On the CPU, growing one tree through a season takes 0.8\,s on average and 25\,s for the row of 32 trees, and building the meshes another 4.1\,s per tree.

\end{document}